\documentclass[letterpaper]{article} % DO NOT CHANGE THIS
\usepackage[preprint]{aaai2027}  % DO NOT CHANGE THIS
\usepackage[hyphens]{url}  % DO NOT CHANGE THIS
\usepackage{graphicx} % DO NOT CHANGE THIS
\usepackage{natbib}  % DO NOT CHANGE THIS AND DO NOT ADD ANY OPTIONS TO IT
\usepackage{caption} % DO NOT CHANGE THIS AND DO NOT ADD ANY OPTIONS TO IT
\usepackage{algorithm}
\usepackage{algorithmic}

\usepackage{amsmath}
\usepackage{amssymb}
\usepackage{amsthm}
\usepackage{bm}
\usepackage{siunitx}
\usepackage{multirow}
\usepackage{tikz}
\usepackage{quantikz}
\usetikzlibrary{decorations.pathreplacing,arrows.meta,calc}
\usepackage[labelformat=simple]{subcaption}

\theoremstyle{definition}
\newtheorem{example}{Example}
\usepackage{braket}
\usepackage{newfloat}
\usepackage{listings}
\DeclareCaptionStyle{ruled}{labelfont=normalfont,labelsep=colon,strut=off} % DO NOT CHANGE THIS
\floatstyle{ruled}
\newfloat{listing}{tb}{lst}{}
\floatname{listing}{Listing}
\usepackage{booktabs}
\usepackage{todonotes}
\newtheorem{proposition}{Proposition}
\newcommand{\keeper}{\textsc{Peaq}}
\newcommand{\prepro}{\textsc{Cluster}}
\newcommand{\Id}{\ensuremath{I}}
\newcommand{\dd}{\mathcal{D}}

\title{Reinforcement Learning for Memory-Aware Equivalence Checking \\ of Quantum Circuits}

\author {
    Suhaib Al-Rousan\textsuperscript{\rm 1},
    Christian Schilling\textsuperscript{\rm 1},
    Max Tschaikowski\textsuperscript{\rm 2},
    Kim Guldstrand Larsen\textsuperscript{\rm 1}
}

\affiliations {
    \textsuperscript{\rm 1}Department of Computer Science, Aalborg University, Aalborg, Denmark\\
    \textsuperscript{\rm 2}Department of Computer Science, Sapienza University of Rome, Rome, Italy\\
    \{suhaibar, kgl, christianms\}@cs.aau.dk, tschaikowski@di.uniroma1.it
}

\begin{document}

\maketitle

\begin{abstract}

Equivalence checking is a critical component of quantum computing toolchains, ensuring that compilation and optimization transformations preserve the functionality of quantum circuits. Although such transformations may substantially modify the circuit structure, the implemented unitary operation must remain unchanged. A state-of-the-art approach to equivalence checking propagates gates from two circuits toward a central identity representation using decision diagrams. While benefiting from potentially compact intermediate representations, the performance is highly dependent on the selection of the gates during the propagation. That approach selects the gates based on simple greedy heuristics, which may be suboptimal and eventually lead to representation blow-up. Moreover, to avoid combinatorial explosion, the choice is limited to the selection between only two gates at a time.

In this work, we propose a general gate-selection framework that replaces the greedy heuristics with a reinforcement-learned policy and allows to select from more than two gates. The agent learns a policy that minimizes the growth of intermediate representations, thereby mitigating the representation blow-up that commonly limits scalability. Furthermore, we introduce a preprocessing technique that eliminates locally equivalent circuit regions in simple cases prior to invoking our more expensive global approach. Experimental results on a diverse set of quantum circuit benchmarks demonstrate that the proposed method allows to overcome memory bottlenecks.

\end{abstract}

\begin{links}
    \link{Code}{https://github.com/srousan18/peaq}
    % \link{Datasets}{https://aaai.org/example/datasets}
    % \link{Extended version}{https://aaai.org/example/extended-version}
\end{links}

\section{Introduction}

Quantum compilation transforms high-level circuits through gate synthesis, qubit mapping, routing, and optimization. While these transformations may substantially alter a circuit, they are must strictly preserve its unitary functionality. Compiler defects and numerical approximations can violate this requirement; recent work has reported equivalence-breaking behaviors associated with small-angle approximations and precision-dependent simplifications \citep{ricciardi2025hybrid}. Quantum circuit equivalence checking (QCEC) addresses this problem by determining whether two circuits implement the same unitary operation up to a global phase \citep{burgholzer2020advanced,wille2024verification}.

QCEC is computationally hard (co-NQP-complete \citep{Tanaka10}, and QMA-complete in the approximate case \citep{janzing2005non}. In practice, however, one often compares an original circuit with a compiled implementation, which exhibits structure. Let $U_G$ and $U_{G'}$ denote the unitary operators implemented by quantum circuits $G$ and $G'$, respectively. Their equivalence can be checked by constructing the composed operator $U_GU_{G'}^\dagger$ (where $\cdot^\dagger$ denotes the conjugate transpose) and showing that it is equal (up to a global phase) to the identity through equivalence transformations. Current approaches are based on decision diagrams \citep{miller2006qmdd,hong2022equivalence}, graphical calculi \citep{kissinger2020reducing,peham2022equivalence}, tensor networks \citep{berezutskii2025tensor}, and algebraic representations \citep{amy2018towards}.

In this work, we focus on the decision-diagram-based construction of $U_GU_{G'}^\dagger$, where the transformations correspond to multiplication by a gate from one of the circuits.
Quantum decision diagrams (DDs) are weighted graphs that represent a unitary symbolically by substructure sharing.
While DDs represent the final identity compactly, intermediate representations during the multiplications may suffer from severe memory blowup if the shared substructures vanish. The peak node count and running time are highly sensitive to the order in which gates from $G$ and $G'$ are applied \citep{burgholzer2020improved}. This order is governed heuristically by what we call an \emph{application scheme}. Existing local heuristics may falter when they cannot adapt to the varying structures of different quantum circuits.

To overcome the limitations of fixed heuristics, we allow to select from all gates of the current circuit frontiers, not only from the next gate in a fixed order as in prior work. Here, the frontier refers to those gates whose predecessors have already been applied, and which are therefore executable next (see Fig.~\ref{fig:keeper} for an example). Moreover, we apply reinforcement learning (RL) to obtain an application scheme. For that, we formulate the gate selection as a Markov decision process (MDP). At each step, an agent selects from one of the circuit frontiers. The observations combine structural features of the candidate gates with statistics of the current DD, including bounded one-step evaluations that estimate the immediate effect of candidate actions.
The reward function is explicitly designed to penalize changes in the current and peak DD sizes, guiding the agent to limit intermediate growth.

To further reduce the intermediate state space for the RL agent, we introduce a local-cluster preprocessing that identifies structurally related regions before the DD checker is invoked. The procedure compares aligned single-qubit segments and regions around two-qubit gates. For these low-dimensional cases, equivalence checking is efficient, allowing verified regions to be removed. This preprocessing reduces the circuit portions passed to the application scheme.

\smallskip

The main contributions of this work are as follows:
\begin{itemize}
\item We generalize the application scheme of DD-based equivalence checking from a choice between two gates to a choice among the whole frontier gates of both circuits.
\item We formulate the application scheme as an RL environment, yielding an agent that learns to optimize cost.
\item We introduce a preprocessing procedure that eliminates locally equivalent circuit regions.
\item We compare our framework against established baselines, demonstrating lower peak DD-node counts across multiple circuit families.
\end{itemize}

\section{Related Work}

\paragraph{Representations and decision procedures.}
Directly representing an $n$-qubit unitary requires a $2^n\times 2^n$ matrix, motivating more compact symbolic representations. DDs share repeated matrix substructures and provide canonical representations under a fixed variable ordering \citep{niemann2015qmdds}. DD-based equivalence checkers exploit circuit reversibility by incrementally constructing $U_GU_{G'}^\dagger$ \citep{burgholzer2020power,burgholzer2020advanced}.

Alternative symbolic approaches offer varied trade-offs. The ZX-calculus, a graphical rewriting framework, uses incomplete automated simplification strategies \citep{kissinger2020reducing,peham2022equivalence}. Tensor decision diagrams combine tensor-network decomposition with DD-based substructure sharing \citep{hong2022tensor}, while Intermediary Matrix Product Operators manage bond growth via spatial sweeps and temporal zones \citep{sander2025equivalence}. Algebraic and semantic methods include reduction approaches \citep{amy2018towards,qTACAS24,qTACAS24DDs,huang2026equivalence} and weighted model counting based on Pauli-basis encodings \citep{mei2024equivalence}. State-space approaches, such as BDDs \citep{wei2022accurate} and automata \citep{chen2023autoq} verify pre-/postconditions instead of constructing full unitary operators. Some methods restrict the circuit class (e.g., constant-depth circuits \citep{yu2025scalable}).

\paragraph{Application schemes and contraction planning.}
When using alternative representations such as DDs, the typical bottleneck is the size of the intermediate representations. For incremental DD construction, \citet{burgholzer2020improved} considered only one gate from each circuit at a time and proposed three heuristics: static alternation, proportional interleaving, and one-step lookahead (cf.\ Appendix~\ref{app:schemes}). A closely related problem is tensor-network contraction, where finding the optimal sequence is NP-hard \citep{chi1997optimizing}, which is why contraction methods also rely on heuristics \citep{gray2021hyper,larsen2024contraction}.

RL has recently been applied to overcome these static limitations, such as using graph neural networks for tensor network contraction \citep{meirom2022optimizing} and an extension to QCEC using a tensor decision diagram representation \citep{AlRousanSTL26}. Our work applies RL to a (quantum) DD-based QCEC procedure, which presents a distinct state and action space: rather than selecting an edge between two tensors, our agent selects an executable gate from the circuit frontiers to update a single central operator DD.

\paragraph{Learning for quantum circuit transformation.}
RL is widely used for quantum circuit synthesis, optimization, and hardware-aware compilation \citep{fosel2021quantum,moro2021quantum}. In those domains, the learned policy constructs or modifies a circuit, necessitating a separate correctness check. In our formulation, the policy merely schedules the execution of exact operations.
Thus, correctness is not affected.

\paragraph{Preprocessing.}
Existing QCEC tools often apply structural preprocessing, such as fusing consecutive single-qubit gates or tracking permutations \citep{burgholzer2020advanced}. Global graphical rewriting via ZX-calculus can also serve as preprocessing to resolve identity-reducible pairs \citep{peham2022equivalence}. Unlike methods based on syntactic normalization, our local-cluster preprocessing compares specific circuit regions through local unitary operators.

\section{Methodology}
\label{sec:methodology}
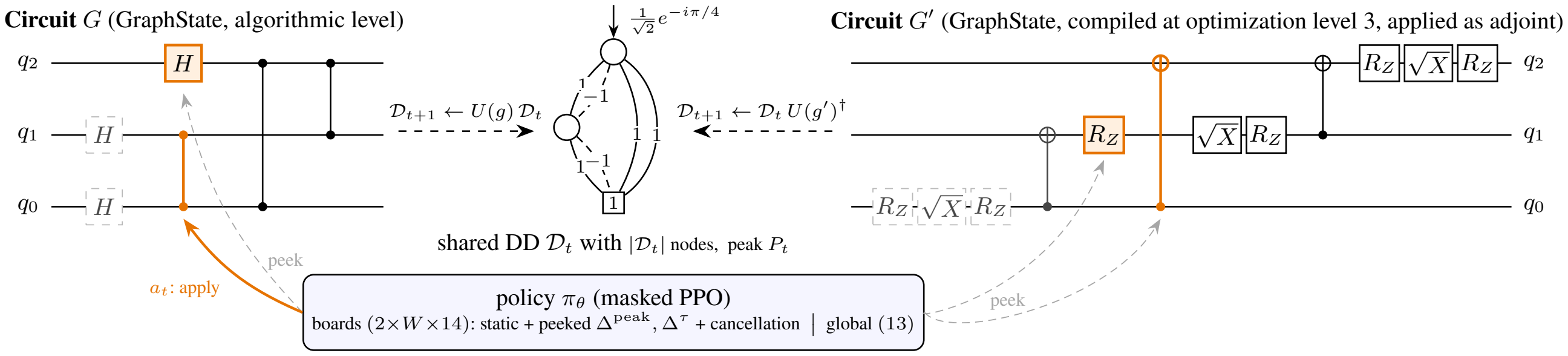
\begin{figure*}[t]
\centering
\resizebox{0.97\textwidth}{!}{%
\begin{tikzpicture}[
  font=\small,
  wire/.style={semithick},
  gate/.style={draw, fill=white, minimum size=4.8mm, inner sep=1pt, semithick},
  consumed/.style={draw=gray!55, text=gray!55!black, dashed, fill=white,
                   minimum size=4.8mm, inner sep=1pt},
  frontier/.style={gate, draw=orange!90!black, line width=1pt, fill=orange!12},
  ddn/.style={circle, draw, semithick, fill=white, minimum size=3.4mm, inner sep=0pt},
  arr/.style={-{Stealth[length=2.4mm]}, semithick},
  peek/.style={-{Stealth[length=2mm]}, densely dashed, gray!70},
  livel/.style={semithick},
  consl/.style={semithick, gray!55!black},
  frontl/.style={line width=1pt, orange!90!black},
]
 
% ------- helper lengths -------
\def\rc{0.06}   % control dot radius (cm)
\def\rt{0.10}   % target circle radius (cm)
 
% =================== LEFT CIRCUIT G (algorithmic) ===================
\begin{scope}[shift={(0,0)}]
  \node[anchor=west] at (-0.75,2.45) {\textbf{Circuit $G$} (GraphState, algorithmic level)};
  \foreach \y/\q in {1.9/{q_2}, 0.95/{q_1}, 0.0/{q_0}} {
    \draw[wire] (0,\y) -- (4.4,\y);
    \node[left=1pt] at (0,\y) {$\q$};
  }
  % consumed: h q0, h q1
  \node[consumed] at (0.7,0.0)  {$H$};
  \node[consumed] at (0.7,0.95) {$H$};
  % frontier: cz q0,q1  and  h q2
  \draw[frontl] (1.75,0) -- (1.75,0.95);
  \fill[orange!90!black] (1.75,0) circle(\rc) (1.75,0.95) circle(\rc);
  \node[frontier] at (1.75,1.9) {$H$};
  % pending: cz q0,q2 ; cz q1,q2
  \draw[livel] (2.8,0) -- (2.8,1.9);
  \fill[black] (2.8,0) circle(\rc) (2.8,1.9) circle(\rc);
  \draw[livel] (3.7,0.95) -- (3.7,1.9);
  \fill[black] (3.7,0.95) circle(\rc) (3.7,1.9) circle(\rc);
\end{scope}
 
% =================== RIGHT CIRCUIT G' (compiled) ===================
\begin{scope}[shift={(10.6,0)}]
  \node[anchor=west] at (-0.4,2.45)
    {\textbf{Circuit $G'$} (GraphState, compiled at optimization level 3, applied as adjoint)};
  \foreach \y in {1.9, 0.95, 0.0} { \draw[wire] (0,\y) -- (8.75,\y); }
  \node[right=1pt] at (8.75,1.9)  {$q_2$};
  \node[right=1pt] at (8.75,0.95) {$q_1$};
  \node[right=1pt] at (8.75,0.0)  {$q_0$};
  % consumed: rz sx rz on q0, cx(0,1)
  \node[consumed] at (0.55,0.0) {$R_Z$};
  \node[consumed] at (1.2,0.0)  {$\sqrt{X}$};
  \node[consumed] at (1.85,0.0) {$R_Z$};
  \draw[consl] (2.6,0) -- (2.6,{0.95+\rt});
  \fill[gray!55!black] (2.6,0) circle(\rc);
  \draw[consl] (2.6,0.95) circle(\rt);
  % frontier: rz q1  and  cx q0,q2
  \node[frontier] at (3.35,0.95) {$R_Z$};
  \draw[frontl] (4.1,0) -- (4.1,{1.9+\rt});
  \fill[orange!90!black] (4.1,0) circle(\rc);
  \draw[frontl] (4.1,1.9) circle(\rt);
  % pending: sx q1, rz q1, cx(1,2), rz sx rz on q2
  \node[gate] at (4.85,0.95) {$\sqrt{X}$};
  \node[gate] at (5.5,0.95)  {$R_Z$};
  \draw[livel] (6.25,0.95) -- (6.25,{1.9+\rt});
  \fill[black] (6.25,0.95) circle(\rc);
  \draw[livel] (6.25,1.9) circle(\rt);
  \node[gate] at (7.0,1.9)  {$R_Z$};
  \node[gate] at (7.65,1.9) {$\sqrt{X}$};
  \node[gate] at (8.3,1.9)  {$R_Z$};
\end{scope}

% =================== CENTER: SHARED DD ===================
 \begin{scope}[shift={(7.45,0.3)},
  dedge/.style={semithick},
  nedge/.style={semithick, densely dashed},
  wlab/.style={fill=white, inner sep=0.6pt, font=\scriptsize},
]
  % nodes
  \node[ddn] (r)  at (0, 1.75) {};
  \node[ddn] (n2) at (-0.62, 0.75) {};
  \node[draw, semithick, minimum size=2.8mm, inner sep=0.5pt] (t) at (0, -0.25) {\scriptsize $1$};
  % root edge with weight
  \draw[-{Stealth[length=1.8mm]}, semithick] (0,2.37) -- (r.north);
  \node[right=1pt, font=\scriptsize] at (0.03,2.17)
    {$\tfrac{1}{\sqrt{2}}e^{-i\pi/4}$};
  % root -> n2 : weights 1 (solid) and -1 (dashed)
  \draw[dedge] (r) to[bend right=16] node[wlab, pos=0.5] {$1$} (n2);
  \draw[nedge] (r) to[bend left=16]  node[wlab, pos=0.55] {$-1$} (n2);
  % root -> terminal : two edges, weight 1 each (solid)
  \draw[dedge] (r) to[bend left=28] node[wlab, pos=0.55] {$1$} (t);
  \draw[dedge] (r) to[bend left=55] node[wlab, pos=0.55] {$1$} (t);
  % n2 -> terminal : weights 1 (solid) and -1 (dashed)
  \draw[dedge] (n2) to[bend right=16] node[wlab, pos=0.45] {$1$} (t);
  \draw[nedge] (n2) to[bend left=16]  node[wlab, pos=0.5] {$-1$} (t);
  % labels
%   \node at (0, 2.75) {shared DD $\dd_t$};
  \node at (0, -0.80) {shared DD $\dd_t$ with \scriptsize $|\dd_t|$ nodes,\ \ peak $P_t$};
\end{scope}

% apply-rule arrows into the DD
\draw[arr, dashed] (4.6,1) -- (6.4,1)
  node[midway, above, sloped] {\scriptsize $\dd_{t+1} \leftarrow U(g)\,\dd_t$};
\draw[arr, dashed] (10.35,1) -- (8.5,1)
  node[midway, above, sloped] {\scriptsize $\dd_{t+1} \leftarrow \dd_t\,U(g')^{\dagger}$};
% =================== POLICY BOX ===================
\node[draw, rounded corners, semithick, fill=blue!4, align=center,
      minimum width=62mm, minimum height=10mm]
  (pol) at (7.45, -1.4)
  {policy $\pi_\theta$ (masked PPO)\\[-1pt]
   \scriptsize boards $(2{\times}W{\times}14)$: static + peeked
   $\Delta^{\mathrm{peak}}, \Delta^{\tau}$ + cancellation \ $\big|$ \
   global $(13)$};

% observation arrow from DD to policy
% \draw[arr] (7.45, -0.8) -- (pol.north)
%   node[midway, right] {\scriptsize observe};

% peek arrows (dashed) to frontier candidates
\draw[peek,bend left=15] (pol.west) to node[pos=0.4, right, near start] {\scriptsize peek} (1.75,1.5);
% controls (4.6,-1.85) and (2.9,-1.1) .. (2.0,-0.16)
\draw[peek] (pol.east) .. controls (11.4,-1.5) and (13.2,-1.2) .. (13.95,0.62)
  node[pos=0.4, right=2mm] {\scriptsize peek};
\draw[peek] (pol.east) .. controls (11.9,-1.8) and (14.0,-1.3) .. (14.7,-0.16);

% chosen action arrow (to the left CZ frontier gate)
\draw[arr, orange!90!black, line width=1pt, bend left=15]
  (pol.west) to node[pos=0.55, below left] {\scriptsize $a_t$: apply} (1.75,-0.16);

\end{tikzpicture}%
}
\caption{One decision step of \keeper{} on the 3-qubit GraphState
benchmark pair: the algorithmic circuit $G$ and its
optimization-level-3 compilation $G'$. Grayed gates have already been processed, and orange
gates form the current frontiers of the two circuit DAGs.
The policy observes candidate features, including one-step ``peeks'' of hypothetically selecting a frontier gate,
as well as a global summary.
From that information, the policy selects one frontier gate. Gates from the left
are applied by left multiplication, while gates from the right are applied as adjoints by
right multiplication.}
\label{fig:keeper}
\end{figure*}

In this section, we formulate the equivalence problem and present our framework, which consists of two complementary components.
\keeper{} is a learned application scheme to select the gates from the
two circuit frontiers with the aim of controlling intermediate DD growth. \prepro{} is an
analytical preprocessing method that removes locally certified
regions before \keeper{} processes the remaining circuits.

\subsection{Problem Formulation}

Let $G=g_m\cdots g_1$ and $G'=g'_{m'}\cdots g'_1$ be $n$-qubit circuits
with unitaries $U_G$ and $U_{G'}$, where the gates~$g$ are indexed in some (non-unique) execution
order. The circuits are equivalent up to a global phase, written $G\simeq G'$, iff
\begin{equation}
  U_G U_{G'}^{\dagger}=e^{i\theta}\Id_{2^n}
  \quad\text{for some }0\leq\theta<2\pi,
  \label{eq:equiv}
\end{equation}
where~$\Id_{2^n}$ denotes the $2^n$-dimensional identity matrix.
Following the incremental DD-based construction by \citet{burgholzer2020advanced}, we maintain a single DD
$\dd$ initialized to the identity and consume gates from both circuits: in iteration~$t$, a
gate taken from $G$ is applied by left multiplication,
$\dd_t \leftarrow U(g)\,\dd_{t-1}$, and a gate taken from $G'$ is applied as its
adjoint by right multiplication, $\dd_t \leftarrow \dd_{t-1}\,U(g')^{\dagger}$.
Here, $U(g)$ denotes the unitary associated with gate~$g$.
We also use the notation $\dd_{t} \leftarrow \dd_{t-1} \circ g$ as a compact shorthand.
Once all $m + m'$ gates are consumed, $\dd$ represents $U_GU_{G'}^{\dagger}$. Following~\eqref{eq:equiv}, equivalence then reduces
to a constant-time identity test on the resulting (canonical) DD. Although the final (identity)
DD is unique and compact for equivalent circuits, intermediate DDs can grow
exponentially depending on the gate-application order. Further background on quantum circuits, decision diagrams, and the identity-based construction is provided in Appendix~\ref{app:background}.

\paragraph{Schedules.}
Each circuit induces a directed acyclic graph (DAG) whose vertices are
the gates and whose edges represent qubit-sharing dependencies (application order).
When we process gates from the DAG, we need to respect these dependencies, and we refer to the set of gates with no unprocessed predecessors as the \emph{frontier}.
A \emph{schedule}
$\sigma = (a_1, \dots, a_{m+m'})$ is a sequence of actions
$a_t \in \{\mathrm{L}, \mathrm{R}\} \times \mathbb{N}$.
An action~$(d, i)$ consumes the gate indexed by~$i$
from the current frontier of the left or right DAG (depending on~$d$). Writing $\dd_t$ for the DD after
$t$ actions ($\dd_0$ representing $\Id_{2^n}$), the cost of a schedule is dominated by its \emph{peak node
count}
\begin{equation*}
  \mathrm{peak}(\sigma) \;=\; \max_{0 \le t \le m+m'} \lvert \dd_t \rvert,
\end{equation*}
where $\lvert \dd \rvert$ denotes the number of DD nodes.
This quantity determines memory consumption, which is the bottleneck in practice; we use it as the primary optimization objective.

Note that, for every complete schedule respecting the DAG constraints,
$\dd_{m+m'}$ represents $U_GU_{G'}^{\dagger}$.
Thus, the final equivalence verdict
is sound irrespective of the schedule's
quality. Yet, the schedule influences the computational cost, as a poor schedule may
increase the peak node count or even lead to inconclusive termination at the resource limit.

\subsection{Peak-Aware Scheduling as an MDP}

We formulate schedule construction as a finite-horizon MDP
(Fig.~\ref{fig:keeper}) and train a policy with \emph{Maskable PPO}
\cite{schulman2017proximal,huang2022closer}.
 
\paragraph{State and observations.}
At step $t$, the state consists of the current DD $\dd_t$, the
unprocessed parts of both DAGs with frontiers $F^{\mathrm{L}}_t$
and $F^{\mathrm{R}}_t$, and the current peak $P_t=\max_{s\le t}|\dd_s|$.
The policy has a fixed-size observation
$o_t=(\mathbf{B}_t,\mathbf{z}_t)$ of this state (i.e., partial observation). The \emph{board}
$\mathbf{B}_t\in\mathbb{R}^{2\times W\times 14}$ describes up to $W$
frontier gates per circuit, ordered by qubit index; larger frontiers
are truncated, and hidden gates become visible when slots free up. Each
row combines \emph{static gate features} (gate type, arity, qubits),
\emph{peeks}, and \emph{cross-frontier matching} features. A peek
hypothetically applies the gate to $\dd_t$, for the first $K\le W$
candidates per circuit, and records the resulting change in log DD
size, in the episode peak ($\Delta^{\mathrm{peak}}$), and in the
normalized trace $\tau(\dd)=\lvert\operatorname{Tr}\dd\rvert/2^n$.
Since $\tau(\dd)=1$ iff $\dd=e^{i\theta}\Id_{2^n}$, the trace signals
progress toward Eq.~\eqref{eq:equiv}. Matching features indicate
whether the opposite frontier contains an exact counterpart of the gate
or a gate on the same qubits or of the same type, and how close their
rotation angles are. The \emph{global context}
$\mathbf{z}_t\in\mathbb{R}^{13}$ summarizes the current and peak DD
sizes, episode progress, and frontier-wide matching and peek
statistics. We use $W=20$ and $K=4$. Appendix~\ref{app:mdp-details}
defines all features.

\paragraph{Actions and transitions.}
The action space is
$\mathcal{A}=\{\mathrm{L},\mathrm{R}\}\times\{1,\dots,W\}$,
realized as a discrete space of size $2W$. Action masking restricts the
available actions to board slots containing valid frontier gates
\cite{huang2022closer}. Transitions are deterministic: the selected gate
is applied to $\dd_t$ by left multiplication for side $\mathrm{L}$ or
adjoint right multiplication for side $\mathrm{R}$, and is then removed
from its DAG. Since each action consumes exactly one gate, every complete
episode contains $m+m'$ transitions and terminates when both DAGs are
empty. The resulting DD is then tested for identity up to global phase.
Practical resource limits may abort a run, in which case the result is
reported as inconclusive; these limits are not part of the MDP
dynamics.

\paragraph{Reward.}
Let $\ell(x)=\log(1+x)$,
$\rho_t=\max(0,\ell(|\dd_t|)-\ell(P_{t-1}))$,
$\delta_t=\ell(|\dd_t|)-\ell(|\dd_{t-1}|)$, and $\Delta\tau_t$ be the
trace change. The step reward is
\begin{equation*}
 r_t=-4\rho_t-0.25[\delta_t]_+ +[-\delta_t]_+
     +0.75\widetilde{s}_t-0.01,
\end{equation*}
where $[x]_+=\max(0,x)$ and
$\widetilde{s}_t=\Delta\tau_t e^{-2\rho_t}$ for positive trace change,
otherwise $\widetilde{s}_t=\Delta\tau_t$. Thus, trace improvement is
discounted when it creates a new memory peak. A bonus of $+2$ is
granted if $\dd_t$ collapses to the identity while gates remain to be
consumed. The final rewards are
\begin{equation*}
 r_{\mathrm{end}}=
 \begin{cases}
  20-3\ell(P)-0.5\,t/T, & \text{solved},\\
  -20-3\ell(P),       & \text{failed/exploded},\\
  -10-2\ell(P),       & \text{timeout},
 \end{cases}
\end{equation*}
where $P$ is the episode peak and $T$ a constant. As every full episode has $t=m+m'$ steps, the term
$0.5\,t/T$ is constant per instance and only normalizes terminal
returns across circuit sizes. Each case penalizes $P$ to align training with the memory objective. The weights were set by hand to rank the terms (not tuned); Section~\ref{sec:evaluation} varies them by $\pm20\%$.

\begin{algorithm}[t]
\caption{\keeper{}: Peak-aware DD application scheme}
\label{alg:keeper}
\begin{algorithmic}[1]
\REQUIRE quantum circuits $G,G'$; trained policy $\pi_\theta$
\STATE Construct circuit DAGs and initialize
$\dd\leftarrow\Id$, $P\leftarrow|\dd|$, $t\leftarrow0$
\WHILE{unconsumed gates remain}
  \STATE Construct frontiers $F_t^{\mathrm L}$ and $F_t^{\mathrm R}$, observation $o_t=(\mathbf B_t,\mathbf z_t)$, and valid-action mask
  \STATE $a_t = (d, g) \leftarrow\pi_\theta(o_t)$ among valid frontier gates
  \STATE $\dd\leftarrow \dd \circ g$ and remove $g$ from its DAG
  \STATE $t \gets t + 1$
\ENDWHILE
  \STATE \textbf{return} identity-check$(\dd)$
\end{algorithmic}
\end{algorithm}

\paragraph{Policy.}
The board and global context are flattened, concatenated, and processed by multilayer perceptrons that parameterize
the policy and value function. Action masking excludes invalid actions before sampling, so learning focuses only on valid scheduling choices. Algorithm~\ref{alg:keeper} summarizes how the trained \keeper{} policy processes two circuits.

\subsection{Functional-Cluster Preprocessing}

Our preprocessing method \prepro{} identifies small regions of equivalent gates in two circuits and removes them, thus efficiently reducing the circuits before applying \keeper{}.

\paragraph{Segments and clusters.}
We flatten a circuit into an indexed sequence
$\bar G=\langle(g_i,q_i)\rangle_{i=1}^{m}$ of gates $g_i$ acting on
qubit tuples $q_i$; as in all our benchmarks, every gate acts on one or
two qubits. For a sub-circuit $S$ (a set of gate indices in circuit order), $\operatorname{supp}(S)$ is the set of qubits its gates touch and
$U_S$ is the ordered product of its gates on $\operatorname{supp}(S)$. Equivalence extends to sub-circuits: $S \simeq S'$ iff $U_S U_{S'}^{\dagger}=e^{i\theta}\Id$ for some~$\theta$.

\begin{figure}[t]
\centering
\begin{subfigure}{\columnwidth}
\centering
\resizebox{0.94\columnwidth}{!}{%
\begin{tikzpicture}[
  font=\small,
  wire/.style={semithick},
  g/.style={draw, fill=white, minimum size=5mm, inner sep=1pt, semithick},
  anc/.style={draw, fill=gray!25, minimum width=3.2mm, minimum height=8mm,
              inner sep=0pt, semithick},
  br/.style={decorate, decoration={brace, mirror, amplitude=4pt}, semithick},
]
  \draw[wire] (0,0) -- (7.6,0);
  \node[left=1pt] at (0,0) {$q$};
  \node[g] at (0.75,0) {\scriptsize$g_1$};
  \node[g] at (1.45,0) {\scriptsize$g_2$};
  \node[anc] (d1) at (2.35,0) {};
  \node[g] at (3.25,0) {\scriptsize$g_3$};
  \node[g] at (3.95,0) {\scriptsize$g_4$};
  \node[anc] (d2) at (4.85,0) {};
  \node[g] at (5.75,0) {\scriptsize$g_5$};
  \node[g] at (6.45,0) {\scriptsize$g_6$};
  \draw[br] (0.4,-0.55) -- (1.8,-0.55)
    node[midway, below=5pt] {\scriptsize segment $s_{q,0}$};
  \draw[br] (2.9,-0.55) -- (4.3,-0.55)
    node[midway, below=5pt] {\scriptsize segment $s_{q,1}$};
  \draw[br] (5.4,-0.55) -- (6.8,-0.55)
    node[midway, below=5pt] {\scriptsize segment $s_{q,2}$};
  \node[align=center] at (3.6,1.05)
    {\scriptsize anchors = two-qubit gates involving $q$};
  \draw[-{Stealth[length=1.8mm]}, gray] (2.85,0.85) -- (d1.north);
  \draw[-{Stealth[length=1.8mm]}, gray] (4.35,0.85) -- (d2.north);
\end{tikzpicture}%
}
\caption{On the wire of qubit~$q$, one-qubit gates form maximal
1q-segments, delimited by anchors (two-qubit gates) touching~$q$.}
\label{fig:cluster-a}
\end{subfigure}

\vspace{2.5mm}

\begin{subfigure}{\columnwidth}
\centering
\resizebox{0.94\columnwidth}{!}{%
\begin{tikzpicture}[
  font=\small,
  wire/.style={semithick},
  g/.style={draw, fill=white, minimum size=5mm, inner sep=1pt, semithick},
  g2/.style={g, minimum height=12mm},
  br/.style={decorate, decoration={brace, mirror, amplitude=4pt}, semithick},
]
  % ---- G (algorithmic) ----
  \node[anchor=west] at (0.0,3.3) {\scriptsize $G$:};
  \draw[wire] (0.55,3.55) -- (7.4,3.55);
  \draw[wire] (0.55,2.85) -- (7.4,2.85);
  \node[left=0pt] at (0.55,3.55) {\scriptsize$q_a$};
  \node[left=0pt] at (0.55,2.85) {\scriptsize$q_b$};
  \node[g]  at (2.25,2.85) {\scriptsize$R_Y(-\alpha)$};
  \node[g2] at (4.0,3.2)  {\scriptsize CZ};
  \node[g]  at (5.75,2.85) {\scriptsize$R_Y(\alpha)$};

  % ---- G' (compiled) ----
  \node[anchor=west] at (0.0,1.75) {\scriptsize $G'$:};
  \draw[wire] (0.55,2.0) -- (7.4,2.0);
  \draw[wire] (0.55,1.3) -- (7.4,1.3);
  \node[left=0pt] at (0.55,2.0) {\scriptsize$q_a$};
  \node[left=0pt] at (0.55,1.3) {\scriptsize$q_b$};
  \node[g] at (1.45,1.3) {\scriptsize$\sqrt{X}$};
  \node[g] at (2.25,1.3) {\scriptsize$R_Z$};
  \node[g] at (3.05,1.3) {\scriptsize$\sqrt{X}$};
  \node[g2] at (4.0,1.65) {\scriptsize CX};
  \node[g] at (4.95,1.3) {\scriptsize$\sqrt{X}$};
  \node[g] at (5.75,1.3) {\scriptsize$R_Z$};
  \node[g] at (6.55,1.3) {\scriptsize$\sqrt{X}$};

  % ---- braces ----
  \draw[br] (1.0,0.85) -- (3.5,0.85)
    node[midway, below=5pt] {\scriptsize pre-context};
  \draw[br] (3.6,0.85) -- (4.4,0.85)
    node[midway, below=5pt] {\scriptsize anchor(s)};
  \draw[br] (4.5,0.85) -- (7.0,0.85)
    node[midway, below=5pt] {\scriptsize post-context};

  % ---- verdict ----
  \node[align=center] at (3.95,-0.3)
    {\scriptsize cluster unitaries on $\{q_a,q_b\}$:\quad
     $U_{C}\,U_{C'}^{\dagger} = e^{i\theta}\,\Id_4$
     \ $\Rightarrow$\ eliminate both clusters};
\end{tikzpicture}%
}
\caption{Two clusters: each anchor (CZ vs.\ its compiled CX form) with
its pre- and post-contexts on the support $\{q_a, q_b\}$. The contexts
differ gate-by-gate, but the full cluster unitaries are equivalent, so
both are removed if no earlier unmatched anchor touches
$q_a$ or $q_b$ (Prop.~\ref{prop:sound}).}
\label{fig:cluster-b}
\end{subfigure}
\caption{\prepro{} building blocks: segments and anchors~\subref{fig:cluster-a} and a context-inclusive cluster pair~\subref{fig:cluster-b}.}
\label{fig:cluster}
\end{figure}

A \emph{1q-segment} is a maximal sequence of single-qubit gates on qubit~$q$, delimited by \emph{anchors}, the two-qubit gates touching~$q$ (Fig.~\ref{fig:cluster-a}). For a group $A$ of anchors that are consecutive in the circuit's anchor list, the \emph{cluster} $C(A)$ adds the surrounding single-qubit context, as shown in Fig.~\ref{fig:cluster-b}:
\begin{multline*}
 C(A)=\{\,i\in\operatorname{span}(A):
       \operatorname{supp}(g_i)\subseteq\operatorname{supp}(A)\,\}\\
 \cup\operatorname{ctx}^{-}(A)\cup\operatorname{ctx}^{+}(A),
\end{multline*}
where $\operatorname{span}(A)$ is the interval of gate indices from the first to the last anchor of~$A$, and $\operatorname{ctx}^{-}(A)$ and
$\operatorname{ctx}^{+}(A)$ are the 1q-segments directly before and after the anchors on each qubit of $\operatorname{supp}(A)$. Clusters are formed only from gates that have not been removed yet. Gates in the span but outside $C(A)$ act on other qubits and commute with $C(A)$, so $U_{C(A)}$ is a local unitary factor of the circuit.

\begin{algorithm}[t]
\caption{\prepro{}: sound functional-cluster matching}
\label{alg:cluster}
\begin{algorithmic}[1]
\REQUIRE flat circuits $\bar{G}, \bar{G}'$;
bounds $\kappa_1, \kappa_2, \nu, \mu$
\STATE $\Lambda, \Lambda' \leftarrow$ anchor lists;\; $i, j \leftarrow 0$
\STATE $V, V' \leftarrow \emptyset$ \COMMENT{\textit{removed gates}};\;
$B \leftarrow \emptyset$ \COMMENT{\textit{blocked qubits}}
\WHILE{$i < |\Lambda|$ \AND $j < |\Lambda'|$ \COMMENT{\textit{anchor pass}}}
  \STATE $P \leftarrow$ group pairs
         $(A, A') = (\Lambda[i{:}i{+}w], \Lambda'[j{:}j{+}w'])$:
  \STATE \quad first $w \le \kappa_1$, $w' \le \kappa_2$, one common qubit pair;
  \STATE \quad then $w, w' \le \nu$,
         $\operatorname{supp}(A) = \operatorname{supp}(A')$,
         $|\operatorname{supp}(A)| \le \mu$
  \IF{some $(A, A') \in P$ has $\operatorname{supp}(A) \cap B = \emptyset$
      and $C(A) \simeq C(A')$}
    \STATE take the first such pair:
           $V \leftarrow V \cup C(A)$,\; $V' \leftarrow V' \cup C(A')$
    \STATE advance $i, j$ past $A, A'$
  \ELSE
    \STATE $B \leftarrow B \cup \operatorname{supp}(\Lambda[i])
           \cup \operatorname{supp}(\Lambda'[j])$
    \STATE advance $i, j$ by one anchor each
  \ENDIF
\ENDWHILE
\FORALL{qubits $q$ with equally many anchors in $\bar{G}, \bar{G}'$
        \COMMENT{\textit{segment pass}}}
  \STATE add the first (last) 1q-segments $s, s'$ of $q$ to $V, V'$
         if $s \simeq s'$ and $s \cap V = s' \cap V' = \emptyset$
\ENDFOR
\STATE \textbf{return} remaining circuits $\bar{G} \setminus V$,\;
$\bar{G}' \setminus V'$
\end{algorithmic}
\end{algorithm}

\paragraph{Matching.}
\prepro{} runs an anchor pass and then a segment pass (Algorithm~\ref{alg:cluster}). The anchor pass walks both anchor lists in order and compares small groups $A$, $A'$ of anchors at the current positions through their clusters. It first tries groups of up to $\kappa_1$ anchors against up to $\kappa_2$ anchors that all act on the same qubit pair; this captures one-to-many decompositions such as
$R_{ZZ}(\alpha)\mapsto\mathrm{CX};R_Z(\alpha);\mathrm{CX}$. 

If none matches, a fallback tries groups up to $\nu$ consecutive anchors $A$ and $A'$ per side with $\operatorname{supp}(A)=\operatorname{supp}(A')$ and the shared support contains at most $\mu$ qubits, which bounds each comparison to $2^{\mu}{\times}2^{\mu}$ unitaries. Equal supports are checked. A
matched pair of clusters is removed from both circuits. If no pair
matches, the two current anchors stay in the remaining circuits and their
qubits become \emph{blocked}: no later cluster touching a blocked qubit
is removed. The segment pass then removes equivalent first or last
1q-segments of each qubit that the anchor pass did not touch. Finally, all
remaining gates are passed on to \keeper{}.

\paragraph{Soundness.}
Equivalent pieces may only be removed at a circuit boundary.
For example, $\mathrm{CX}_{01};\mathrm{CZ};\mathrm{CX}_{01}$ and
$\mathrm{CX}_{10};\mathrm{CZ};\mathrm{CX}_{10}$ are not equivalent; however, if we were to
remove the equal middle CZ after the mismatched first anchors, the remaining circuits would simplify to the identity, which would be wrong. This is why we use blocking.

\begin{proposition}[Sound reduction]
\label{prop:sound}
Let $R, R'$ be the remaining circuits that Algorithm~\ref{alg:cluster}
returns for $G, G'$. Then $G \simeq G'$ iff $R \simeq R'$. In
particular, if $R$ and $R'$ are empty, then $G \simeq G'$.
\end{proposition}
\begin{proof}
Take the removals in the order the algorithm performs them, and let
$H, H'$ be the remaining circuits before $(C, C')$ with $C \simeq C'$ is
removed. A removed cluster $C=C(A)$ is a prefix of $H$ on
$\operatorname{supp}(A)$: every earlier anchor touching these qubits was
matched and removed, since otherwise its qubits would be blocked, and
every earlier single-qubit gate on them lies in $\operatorname{ctx}^{-}(A)$
or in an earlier removed cluster. As gates on other qubits commute with
$C$, we have $U_H=U_{H\setminus C}\,U_C$, likewise for $H'$, and thus
$U_H U_{H'}^{\dagger}=e^{i\theta}\,U_{H\setminus C}\,U_{H'\setminus C'}^{\dagger}$.
A removed first segment is a prefix in the same way. A removed last
segment $S$ is a suffix, which gives
$U_H U_{H'}^{\dagger}=e^{i\theta}\,U_S\bigl(U_{H\setminus S}\,U_{H'\setminus S'}^{\dagger}\bigr)U_S^{\dagger}$,
a multiple of $\Id$ iff the middle factor is. Hence, every removal
preserves equivalence and non-equivalence, and induction over the
removals proves the claim.
\end{proof}

\paragraph{Cost.}
For $N$ gates, of which $N_a$ are anchors, the anchor pass takes at
most $N_a$ steps, each testing at most $\kappa_1\kappa_2+\nu^2$ group
pairs. A test collects two clusters of at most $\ell$ gates
($O(\mu N)$), builds their $2^{\mu}{\times}2^{\mu}$ unitaries
($O(\ell\, 4^{\mu})$) and compares them ($O(8^{\mu})$). With the linear
segment pass, \prepro{} runs in
$O\bigl(N + N_a(\kappa_1\kappa_2+\nu^2)(\mu N+\ell\, 4^{\mu}+8^{\mu})\bigr)$
time, which is $O(N^2)$ for fixed bounds.

\section{Evaluation}
\label{sec:evaluation}
% Generated rows: experiments/camera_ready_outputs.py (qcec_rl_dd repo), from
% results/rebuttal/e1_mqtbench.jsonl, e3_qcec_mqtbench.jsonl (+ recheck_tolerant.jsonl).
\begin{table*}[t]
  \centering
  \setlength{\tabcolsep}{3.5pt}
\caption{Mean peak DD nodes over verified runs and mean wall-clock time on the
156 equivalent MQT Bench pairs (2--20 qubits). ``\prepro{} solved'' counts the
pairs that \prepro{} certifies without building a DD ($^*$: all pairs of the
family). \keeper{} and \keeper{}\,\&\,\prepro{} aggregate all five seeds.
\emph{Greedy} uses \keeper{}'s frontier and peek features without learning;
the baseline schemes take each circuit's gates in circuit order, and
\emph{Proportional} is MQT QCEC's scheme. All DD schedulers run in
the same backend with a $2{\times}10^4$-node and 60\,s limit; the best peak
among them is in \textbf{bold}. MQT QCEC (default, C++) does not report DD
sizes.}
  \label{tab:p1_families}
  \begin{tabular}{l r r rr rr c rrrr r}
    \toprule
    \multirow{2}{*}{\textbf{Family}} & \multirow{2}{*}{\textbf{Pairs}} & \multicolumn{1}{c}{\prepro} & \multicolumn{2}{c}{\textbf{\keeper{}}} & \multicolumn{2}{c}{\textbf{\keeper{} \& \prepro}} && \multicolumn{4}{c}{\textbf{Peak of other DD schedulers}} & \textbf{QCEC} \\
    \cmidrule(lr){4-5}\cmidrule(lr){6-7}\cmidrule(lr){9-12}
    & & \multicolumn{1}{c}{solved} & \textbf{Peak} & \textbf{Time} & \textbf{Peak} & \textbf{Time} && \textbf{Greedy} & \textbf{Naive} & \textbf{Prop.} & \textbf{Lookah.} & \textbf{Time} \\
    \midrule
DJ & 19 & 19/19 & \textbf{22} & 82\,ms & none$^*$ & 7\,ms &  & \textbf{22} & \textbf{22} & \textbf{22} & \textbf{22} & 13\,ms \\
GHZ & 19 & 19/19 & \textbf{3.0} & 18\,ms & none$^*$ & 5\,ms &  & \textbf{3.0} & 6.7 & 6.3 & \textbf{3.0} & 12\,ms \\
BV & 19 & 7/19 & 4.0 & 54\,ms & 4.2 & 42\,ms &  & \textbf{3.9} & 6.1 & 4.9 & \textbf{3.9} & 13\,ms \\
W-State & 19 & 19/19 & \textbf{13} & 87\,ms & none$^*$ & 8\,ms &  & \textbf{13} & 37 & 15 & \textbf{13} & 12\,ms \\
QNN & 19 & 19/19 & 6.7 & 188\,ms & none$^*$ & 9\,ms &  & \textbf{5.8} & 12 & 249 & 6.7 & 13\,ms \\
GraphState & 3 & 3/3 & 3.4 & 19\,ms & none$^*$ & 4\,ms &  & \textbf{3.0} & 7.7 & \textbf{3.0} & \textbf{3.0} & 11\,ms \\
QAOA & 19 & 1/19 & \textbf{6.3} & 372\,ms & 6.3 & 374\,ms &  & 7.2 & 2.5k & 150 & 908 & 23\,ms \\
QFT-Ent. & 1 & 1/1 & \textbf{6.0} & 16\,ms & none$^*$ & 7\,ms &  & \textbf{6.0} & \textbf{6.0} & \textbf{6.0} & \textbf{6.0} & 11\,ms \\
VQE-SU2 & 19 & 19/19 & 4.2 & 292\,ms & none$^*$ & 15\,ms &  & \textbf{4.1} & 1.2k & 36 & \textbf{4.1} & 15\,ms \\
VQE-RealAmp & 19 & 19/19 & \textbf{4.1} & 247\,ms & none$^*$ & 13\,ms &  & \textbf{4.1} & 1.2k & 16 & \textbf{4.1} & 13\,ms \\
    \midrule
\textbf{All} & 156 & 126/156 & 7.8 & 164\,ms & 5.5 & 58\,ms &  & \textbf{7.7} & 287 & 61 & 97 & 14\,ms \\
Max &  &  & 40 &  & 7 &  &  & 40 & 11.6k & 1.4k & 7.7k &  \\
Verified &  &  & 780/780 &  & 780/780 &  &  & 156/156 & 118/156 & 156/156 & 152/156 & 155/156 \\
    \bottomrule
  \end{tabular}
\end{table*}

We evaluate our proposed framework (\keeper{} \& \prepro) on pairs of equivalent
and non-equivalent circuit families. Peak DD node count is the
primary metric because it determines memory consumption (and thus often
completion of a run).

\subsection{Experimental Setup}

\paragraph{Benchmarks and reference verdicts.}
We use benchmarks from MQT Bench \citep{quetschlich2023mqtbench}. Each circuit pair consists of an
algorithm-level circuit and its compilation with the Qiskit transpiler at optimization level~3 to $\{R_Z,\sqrt{X},X,\mathrm{CX}\}$. We consider 185 pairs from ten circuit families (DJ, GHZ, BV, W-State, QNN, QAOA, GraphState, QFT-Entangled, and two VQE ans\"atze) over 2--20 qubits, with QFT-Entangled limited to 16 qubits.

Reference verdicts come from MQT QCEC \citep{burgholzer2020advanced}:
156 pairs are equivalent and 29 are not. The latter are artifacts of the
benchmark files: the compiled QFT-Entangled circuits (from 3 qubits)
differ from the algorithm by the final qubit-reversal permutation, and
the compiled GraphState circuits (from 6 qubits) by a product of CZ
gates, i.e., they prepare a different graph state. We confirmed both
with exact unitaries for all such pairs up to 11 qubits. No evaluated method wrongly yields \textsf{equivalent} for any of them.

\paragraph{Baselines and metrics.}
We implemented \emph{naive} alternation, \emph{proportional} interleaving, and one-step \emph{lookahead} \citep{burgholzer2020advanced} as baseline heuristics using the
same environment and DD backend as \keeper{} for fair comparison (cf.\ Appendix~\ref{app:schemes}).
Unless stated otherwise, the experiments do not use \prepro{}, whose effect is reported separately, with bounds $\kappa_1=2$, $\kappa_2=3$, $\mu=4$, and $\nu=3$.

\paragraph{Training and implementation.}
We trained our policy using freshly generated random, QAOA-like, QNN-like, graph-like, BV-like, and QFT-like circuits with randomized parameters, depths, and transpiler seeds, compiled to the same native gate set; all evaluation circuits are held out. We use curriculum learning, starting at 6 qubits and raising the maximum size every $5{\times}10^5$ steps until 20 qubits at $3.5{\times}10^6$ steps; the remaining $6.5{\times}10^6$ steps use the full range. A 30-trial Optuna \citep{akiba2019optuna} search ($10^6$ steps per trial) selected the PPO hyperparameters, and we train five independent policies for $10^7$ steps each. These policies were trained, and all times measured, on a 2024 MacBook Air (Apple M3, 16\,GB). Appendices~\ref{app:hpo} and~\ref{app:training} list the hyperparameters, generator, software versions, and training times.

\subsection{Equivalent-Circuit Results}

Table~\ref{tab:p1_families} reports per-family peaks and running times
on the 156 equivalent pairs. All five learned policies prove every pair equivalent
(780/780 runs), with mean peak 7.8 and maximum peak 40 nodes. The baseline
schemes are less reliable: \emph{naive} verifies 118 pairs and
\emph{lookahead} verifies 152 pairs within the limits; \emph{lookahead} has mean
peak 4 on both VQE families but 908 on QAOA, while \emph{proportional}
verifies all pairs but peaks at 249 nodes on average on QNN and
150 on QAOA. \keeper{} stays at 5--7 nodes on QAOA through 20 qubits.

\paragraph{Same-information baselines.}
To separate learning from the larger action space, we evaluate
non-learned schedulers over exactly \keeper{}'s candidates
and peeks: \emph{greedy} takes the candidate with the lowest
peak increase, and beam search keeps the $B$ best partial schedules. On
MQT Bench, greedy nearly matches \keeper{} (mean peak 7.7 vs.\ 7.8, both
with maximum 40), and beam search with $B=4$ reaches 8.1 while keeping
four DDs alive and needing $2.6\times$ \keeper{}'s DD multiplications
($5.2\times$ for $B=8$). Much of the gain over baseline schemes therefore
comes from frontier-level selection with peeks; learning adds robustness
in the worst case: on 969 random pairs (below), \keeper{}'s maximum peak
is 37, against 94 for greedy and 44 for beam search. On the 32 MQT Bench
pairs with at most 5 qubits, where the minimum peak over all schedules
can be computed exactly by exhaustive search, \keeper{} is optimal in 78\% of the runs (mean gap
0.44 nodes), greedy in 81\%, and beam search ($B=8$) in 84\%.

\paragraph{Memory including peeks.}
Reported peaks refer to the DDs built from the selected actions. Including
the hypothetical DDs built while peeking, \keeper{}'s largest DD is 40 nodes on MQT Bench, 97 on the random pairs, and 118 at
21--30 qubits, whereas \emph{lookahead}'s peak reaches 65{,}582 nodes.

\paragraph{Comparison with MQT QCEC.}
MQT QCEC (C++) verifies 155 of 156 pairs with its default
configuration, which uses ZX-calculus rewriting, and all 156 without it,
in a median of 12\,ms, compared with 94\,ms for our Python prototype of
\keeper{}. \keeper{} therefore offers no runtime advantage; its benefit
is the size of the intermediate DD. QCEC does not report DD sizes, so we
run its proportional scheme in our backend as a proxy: its peaks are 4--37$\times$
larger than \keeper{}'s on QAOA, VQE, and QNN (mean 61 vs.\ 7.8, maximum
1{,}382 vs.\ 40).

\paragraph{Effect of preprocessing.}
\prepro{} certifies 126 of 156 pairs without building a DD: all
pairs from eight families, but only 7 out of 19 BV pairs and 1 out of 19 QAOA pairs,
where compilation changes the interaction order. It takes 8.5\,ms per
pair on average. On the 30 remaining pairs, \keeper{} keeps its peak at
5.5 nodes on average (maximum 7), and the mean running time of the
combined pipeline drops from 164 to 58\,ms (median 9\,ms). Coverage is
robust to the bounds: varying $\kappa_1$, $\kappa_2$, or raising $\nu$
is equally effective, while $\nu=1$ or $\mu=2$ lowers coverage to 98 and 101
pairs (see Appendix~\ref{app:results}).

\paragraph{Non-equivalent circuits.}
We construct 95 mutants by deleting one or three random gates (CX where possible), swapping
the arguments of a random CX gate, or shifting every $R_Z$ angle by
$10^{-1}\pi$ or $10^{-2}\pi$ (6--18 qubits). No method ever returns
\textsf{equivalent}, and \prepro{} never certifies a mutant. Within the
limits, \keeper{} correctly returns \textsf{not equivalent} in 76.4\% of
its runs (other DD schedulers: 74.7--76.8\%; MQT QCEC: 76 of 95); the
remaining runs hit the node limit (19.2\%) or the time limit (4.4\%)
because the DD grows (median 5{,}406 nodes at the time limit). A simulation pre-check complements this: QCEC's simulation checker refutes 86 mutants; running
it before \keeper{} decides 90.5\% of the runs.

\begin{figure}[!t]
\centering
\includegraphics[width=\columnwidth]{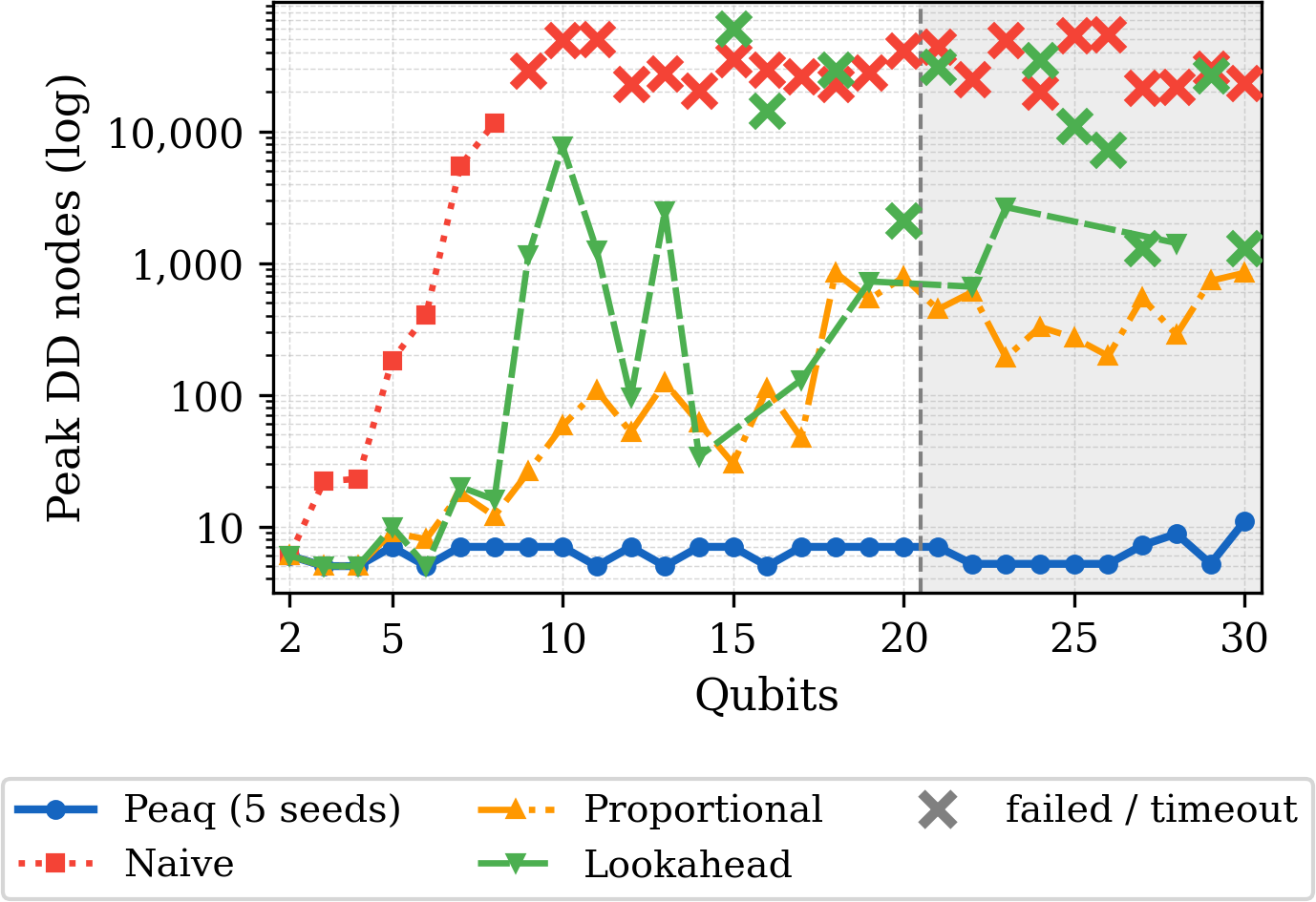}
\caption{QAOA peak DD nodes (2--30 qubits) (\keeper{}: mean over
five seeds). The dashed line is the 20-qubit training limit.}
\label{fig:qaoaextrap}
\end{figure}

\begin{figure}[!t]
\centering
\includegraphics[width=\columnwidth]{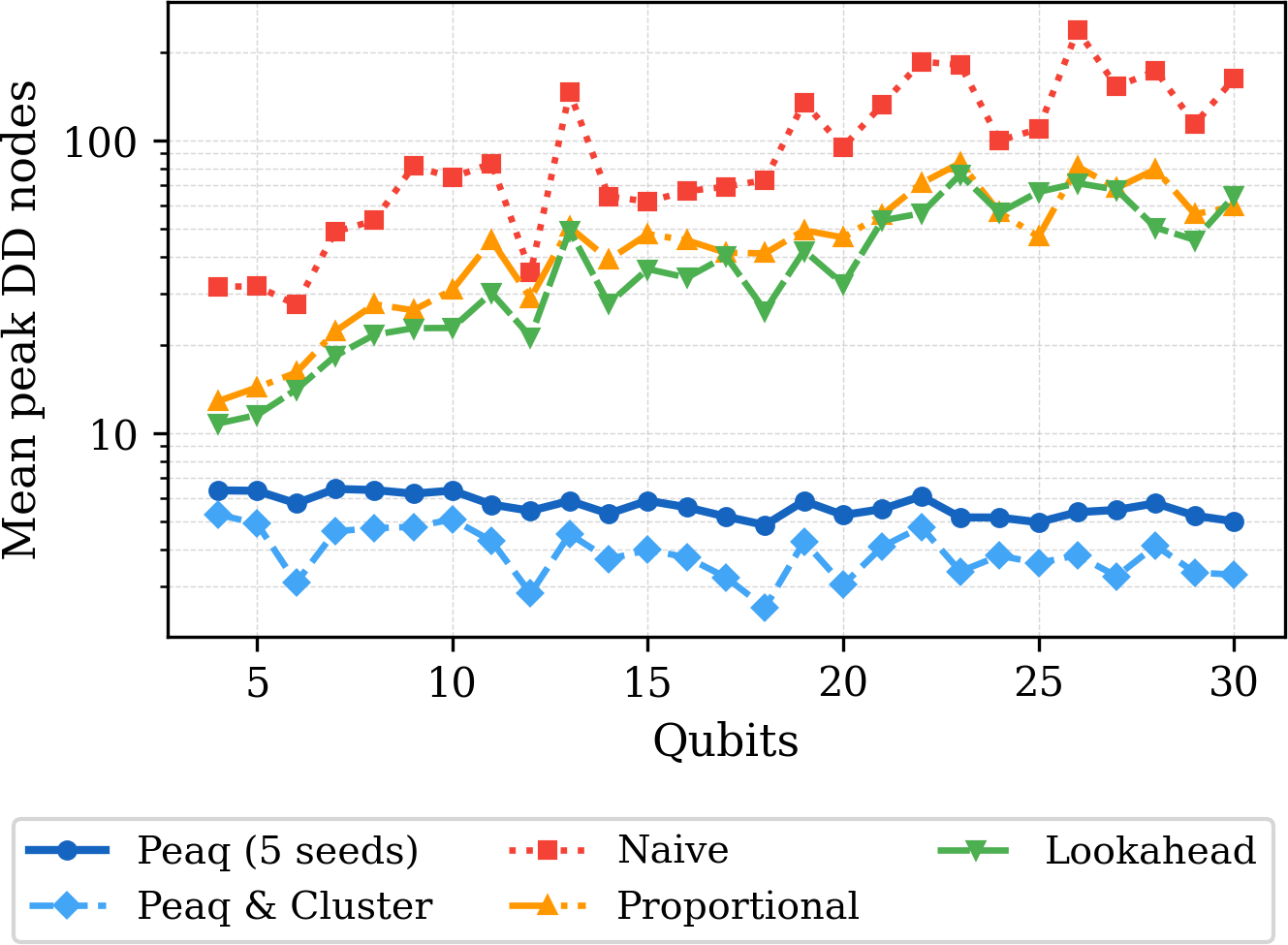}
\caption{Mean peak DD nodes (4--30 qubits) on 969 random equivalent
pairs.}
\label{fig:random_peak}
\end{figure}

\begin{figure}[t]
\centering
\includegraphics[width=\columnwidth,trim=0 6.5bp 0 11.5bp,clip]{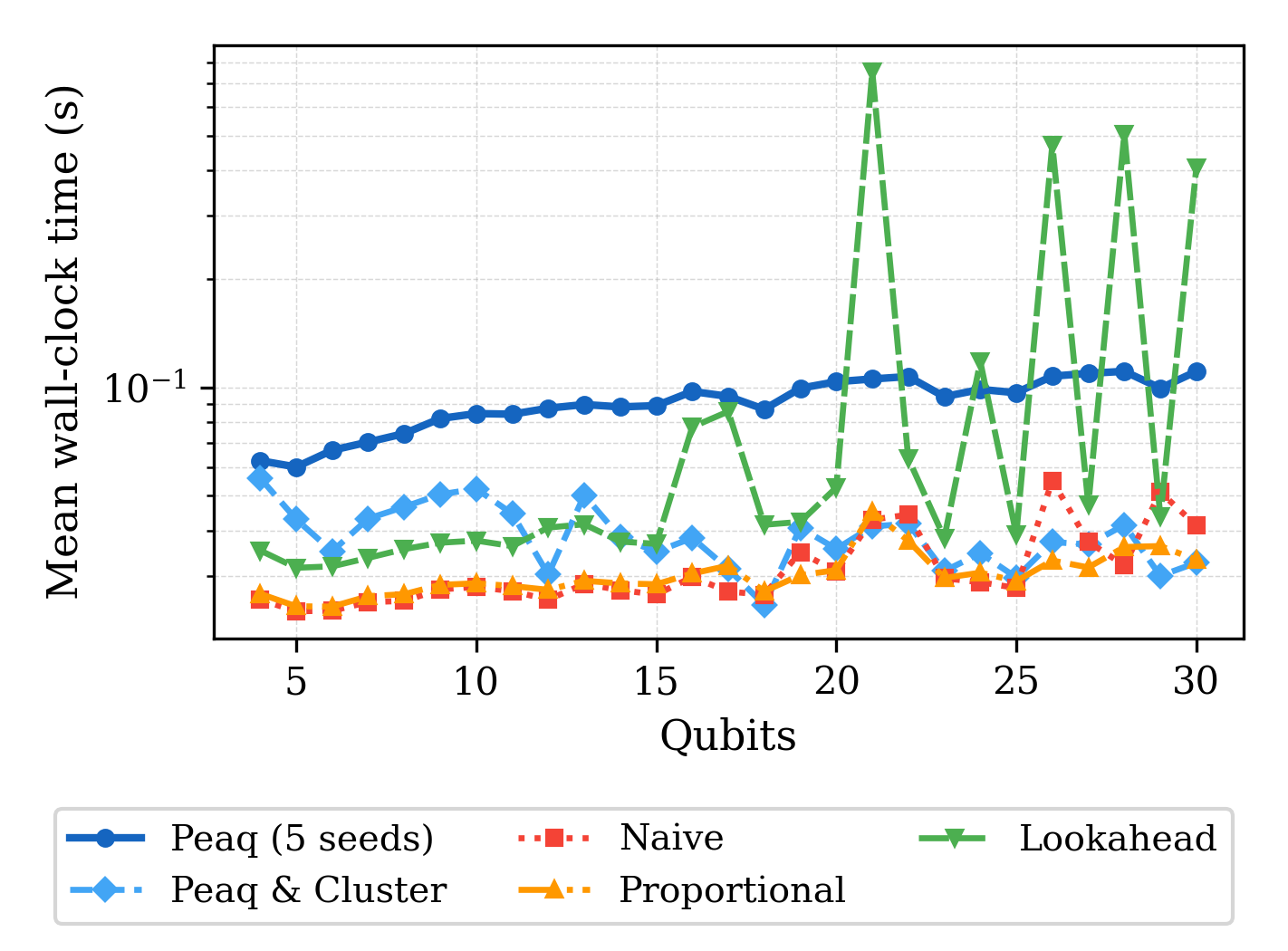}
\caption{Mean wall-clock time over circuit size on the 969 random
equivalent pairs.}
\label{fig:app-random-time}
\end{figure}

\paragraph{Seed stability and width.}
The five trained policies have identical success sets on MQT Bench, with mean
peaks between 7.81 and 7.87 and maximum 40 each. Without retraining, at
21--30 qubits they verify all 80 equivalent pairs of eight families
(mean peak 16.1, maximum 118), although the frontier window $W=20$
truncates 6.7\% of the steps; \emph{lookahead}, \emph{proportional}, and
\emph{naive} verify 73, 78, and 50 pairs. QAOA stays at 5--11 nodes
(Fig.~\ref{fig:qaoaextrap}). From 32 to 64 qubits (36 pairs), every
seed verifies every pair, whereas MQT QCEC misses all four QAOA pairs
within 300\,s by default and the 64-qubit one without ZX, which \keeper{}
verifies in 15\,s; at this scale, however, greedy achieves smaller DDs on
BV and W-State. On 969 random equivalent pairs with 4--30 qubits
(Fig.~\ref{fig:random_peak}), \keeper{} has mean peak 5.6 and maximum 37
(3.9 with \prepro{}), against 39--101 and 926--3{,}525 for the baseline
schemes (6.5--91 and 46--3{,}524 if they take the gates in our
frontier's qubit order), while taking 91\,ms per pair (Fig.~\ref{fig:app-random-time}; Appendix~\ref{app:results}).

% Generated rows: experiments/camera_ready_outputs.py (qcec_rl_dd repo).
\begin{table}[t]
  \centering
  \footnotesize
  \setlength{\tabcolsep}{1.6pt}
  \begin{tabular}{l r rrr rrr}
    \toprule
    & & \multicolumn{3}{c}{\textbf{Verified (\%)}} & \multicolumn{3}{c}{\textbf{Mean peak}} \\
    \cmidrule(lr){3-5}\cmidrule(lr){6-8}
    \textbf{Shift} & $N$ & \textbf{\keeper{}} & \textbf{QCEC$^-$} & \textbf{QCEC} & \textbf{\keeper{}} & \textbf{Greedy} & \textbf{Prop.} \\
    \midrule
    Qiskit O0--O3 & 196 & 100 & 100 & 99.5 & 7.2 & 6.7 & 263 \\
    Gate sets (3) & 147 & 99.0 & 96.6 & 96.6 & 16 & 29 & 189 \\
    Devices (7) & 343 & 91.1 & 92.4 & 88.0 & 90 & 138 & 553 \\
    TKET & 98 & 100 & 100 & 100 & 7.1 & 6.6 & 380 \\
    \bottomrule
  \end{tabular}
  \caption{Frozen policies under distribution shift (trained only on unrouted
  Qiskit-O3 circuits over $\{R_Z,\sqrt{X},X,\mathrm{CX}\}$ with 4--20 qubits).
  $N$: equivalent pairs. Verified: share of them (\keeper{}: runs of all five seeds);
  QCEC$^-$: MQT QCEC without ZX. Mean peak DD nodes over the pairs that every DD
  scheduler can verify.}
  \label{tab:shift}
\end{table}

\subsection{Generalization and Ablation}

\paragraph{Distribution shift.}
Table~\ref{tab:shift} evaluates the frozen policies on circuits compiled
differently from training: at Qiskit optimization levels 0--3, to three
other gate sets, for seven devices of IBM, OQC, Rigetti, and IonQ with
native gates and routing, and by TKET \citep{sivarajah2020tket} (Appendix~\ref{app:results}).
\keeper{} verifies at least as many pairs as MQT QCEC except on routed devices
(91.1\% vs.\ 92.4\%), where all tools fail mostly on the largest routed
QAOA, QFT-Entangled, and VQE circuits. Its DDs are always far smaller than with
QCEC's scheme, but not uniformly smaller than greedy's,
which achieves slightly smaller DDs at Qiskit O0--O3 with TKET on four devices.

\paragraph{Feature ablation.}
We retrain variants with the main models' settings (up to five seeds,
$10^7$ steps), zeroing feature groups in training and evaluation: the
peek features, the matching features, both, or only
$\Delta^{\mathrm{peak}}$; a \emph{strict} variant also hides the
corresponding global summaries. Compared with a retrained control (mean
peak 8.6 at $3{\times}10^6$ steps and 8.3 at $10^7$, all verified),
removing peeks slows learning (11.4 normal and 45.8 strict at
$3{\times}10^6$ steps) and, although the variant catches up on MQT Bench
by $10^7$ steps (two seeds), leaves larger worst cases on random circuits (maximum
627 and 136 vs.\ 45). Removing both groups always fails: at
$10^7$ steps, mean peak 95 (93.7\% verified) and 119 strict (97.2\%).
Removing only matching or $\Delta^{\mathrm{peak}}$ gives 7.8--8.4
at $10^7$ steps. At least one group is thus necessary, and peeks speed up
learning and bring robustness to the worst case (Appendix~\ref{app:ablation}).

\paragraph{Design choices.}
Optuna tuned only the PPO hyperparameters. Retraining with each of the
seven reward parameters scaled by $0.8$ or $1.2$ (up to five seeds each)
gives mean peaks 7.8--10.3 with at least 99.2\% verified for 13 of the
14 variants; with the new-peak weight $\times1.2$, one seed does not
converge. Retraining with $W\in\{10,40\}$ or $K\in\{2,8\}$ gives
7.9--8.5 with all pairs verified, although $W=10$ truncates 16.8\% of
the steps; without peeks ($K=0$), only 95.0\% are verified.

\section{Conclusion}
We have formulated the DD application scheme for quantum circuit
equivalence checking as a sequential decision-making problem over the circuit
frontiers and trained a memory-aware RL policy for it. On 156 equivalent
MQT Bench pairs, five independently trained policies verify every pair
with mean peak 7.8 and maximum 40 nodes, against maxima of
$1.4{\times}10^3$--$1.2{\times}10^4$ for the baseline schemes, and the
frozen policies carry over to other compilers, gate sets, devices, and
up to 64 qubits. A non-learned greedy scheduler over the same features
comes close on MQT Bench, so much of the gain stems from the
design, while learning improves the worst case. Moreover, our sound
preprocessing \prepro{} certifies 126 of the 156 pairs without building
a DD. Future work includes hybrid circuits and permutation-invariant
policies.

\section*{Acknowledgments}
This work was supported by the Danish e-infrastructure Consortium (DeiC) under reference number 4316-00006B, the Danish National Research Foundation (DNRF) through the Center CLASSIQUE under grant number 187, the Innovation Fund Denmark under reference number 5366-00005B, the Villum Investigator Grant S4OS under reference number 37819, and the grant QUMOBA of Sapienza University under reference number RM125199BAE72522.

\bibliography{aaai2027}


\clearpage
\makeatletter
% expandable input of generated table rows (\input breaks \bottomrule in tabulars)
\newcommand{\tabrows}[1]{\input{tab_app/#1.tex} }
\makeatother

\appendix

\section{Background}
\label{app:background}

We provide a brief introduction to quantum circuits, quantum decision diagrams (DDs), and DD-based equivalence checking.

\subsection{Qubits, Gates, and Circuits}

The state of an $n$-qubit system is a unit vector in $\mathbb{C}^{2^n}$, and
every operation on such a system is a unitary matrix
$U\in\mathbb{C}^{2^n\times2^n}$. Unitarity, defined as $UU^{\dagger}=U^{\dagger}U=I$,
implies $U^{-1}=U^{\dagger}$, so every quantum operation is reversible.

A \emph{quantum gate}~$g$ is a unitary operation acting on one or multiple qubits; we abuse notation and also refer to~$g$ as the corresponding extension to a full-dimensional unitary.
A \emph{quantum circuit} $G=g_m\cdots g_1$ is a sequence of gates written in
execution order. Since operators compose right to left, the unitary realized by
the circuit is the reverse-order product $U_G=U_m\cdots U_1$, where
$U_i$ corresponds to $g_i$. The inverse of a circuit is obtained by reversing the sequence
and inverting each gate, $G^{-1}=g_1^{-1}\cdots g_m^{-1}$.

\begin{example}\label{ex:bell}
Let $n=2$ and let $G=g_2g_1$ with $g_1=H$ on qubit~$q_0$ and $g_2=\mathrm{CX}$ with
control qubit~$q_0$ and target qubit~$q_1$, i.e.,
\[
  U_1=\tfrac{1}{\sqrt2}\begin{pmatrix}1&1\\1&-1\end{pmatrix}\otimes I_2 ,
  \qquad
  U_2=\begin{pmatrix}
    1&0&0&0\\ 0&0&0&1\\ 0&0&1&0\\ 0&1&0&0
  \end{pmatrix},
\]
in the computational basis, which is ordered as
$\ket{q_1q_0}\in\{\ket{00},\ket{01},\ket{10},\ket{11}\}$. The circuit unitary is
\begin{equation}
  U_G=U_2U_1=\frac{1}{\sqrt{2}}
  \begin{pmatrix}
    1 & 1 & 0 & 0\\
    0 & 0 & 1 & -1\\
    0 & 0 & 1 & 1\\
    1 & -1 & 0 & 0
  \end{pmatrix}.
  \label{eq:bellmatrix}
\end{equation}
Applied to $\ket{00}$ it produces $(\ket{00}+\ket{11})/\sqrt2$, an entangled
state.
\end{example}

\subsection{Quantum Decision Diagrams}
 
\begin{figure}[!tb]
\centering
\includegraphics[height=63mm]{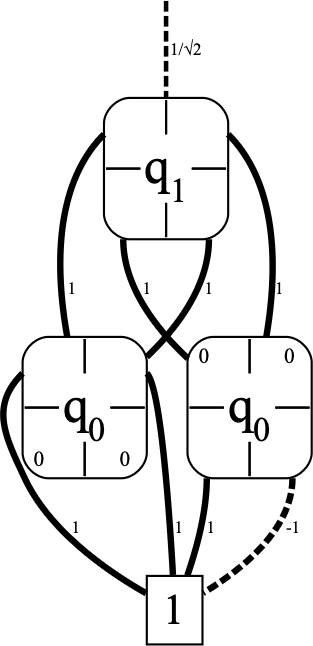}
\caption{Decision diagram for the circuit unitary of Eq.~\eqref{eq:bellmatrix}.
Each node potentially has four successor edges, ordered $U_{00}, U_{01}, U_{10}, U_{11}$;
zero quadrants are visualized as stubs without an edge instead. The two $q_0$ nodes are each reached twice, and hence three nodes
suffice to represent the matrix with sixteen entries (not counting the terminal node ``1'').}
\label{fig:app-dd}
\end{figure}

Writing a unitary out as a $2^n\times2^n$ matrix is exponential in $n$, which is why we use
compact symbolic representations instead. A quantum decision diagram (DD)
represents a unitary by recursively splitting it into four quadrants,
\[
  U=\begin{pmatrix}U_{00}&U_{01}\\ U_{10}&U_{11}\end{pmatrix},
\]
until single complex numbers remain \cite{niemann2015qmdds}. The split
corresponds to the action of $U$ conditioned on the topmost qubit: $U_{ij}$
describes how the rest of the system is transformed given that this qubit is
mapped from $\ket{i}$ to $\ket{j}$.
Concretely, a DD is a rooted, weighted, directed acyclic graph, and each split corresponds to adding four
successor edges to a node.
An example is shown in Fig.~\ref{fig:app-dd}.

Compactness stems from two sources. Quadrants that are identical are
represented by the same node, and edge weights allow quadrants that differ only
by a scalar factor to be shared as well. Because edge weights make a single
terminal node sufficient, the terminal node conventionally does not count toward the
size of a DD \cite{burgholzer2020advanced}; we follow that convention, so \emph{node count} always refers to the number of non-terminal nodes. Under a fixed
variable order and a normalization rule (for instance, division by the
leftmost non-zero edge weight) the representation is canonical, so once two
circuits are represented as DDs, comparing them is a constant-time
comparison of the roots.

\begin{example}\label{ex:belldd}
Decomposing Eq.~\eqref{eq:bellmatrix} at the first level yields
\[
  U_{00}=U_{11}=\tfrac{1}{\sqrt2}\begin{pmatrix}1&1\\0&0\end{pmatrix},
  ~~~
  U_{01}=U_{10}=\tfrac{1}{\sqrt2}\begin{pmatrix}0&0\\1&-1\end{pmatrix}.
\]
There are only two distinct quadrants, each appearing twice, so both are shared. The
resulting DD, shown in Fig.~\ref{fig:app-dd}, consists of one root node and
two successors, whereas the explicit matrix has sixteen
entries.
\end{example}

The identity is one of the best cases for this representation: all diagonal quadrants
are recursively identical and all off-diagonal quadrants are zero, so
$I_{2^n}$ requires exactly $n$ nodes.\footnote{Node counts quoted in this appendix follow the results by
\citet{burgholzer2020advanced}: the DD package they used had a lower compression capability, e.g., the identity
over $n$ qubits uses $n$ nodes. The DD package used in the main paper is a newer version that achieves higher compression, e.g., the identity is represented implicitly so that the DD uses a single node.
Absolute counts are therefore not directly comparable between this appendix and the
main paper. However, relations within the appendix are still valid.}

\subsection{DD-Based Equivalence Checking}
\label{app:identity}

Two circuits $G$ and $G'$ are equivalent iff their system matrices agree up to a
global phase, $U_G=e^{i\theta}U_{G'}$.
Note that the global phase is fundamentally unobservable.
The obvious DD-based procedure is to build a DD for each circuit and
compare the roots.
Indeed, this procedure has been explored, but it has two
drawbacks. First, representing the full functionality of a circuit may still be
exponential. Second, even when the \emph{final} DD is
compact, the \emph{intermediate} DDs produced while constructing the circuit DD by multiplying the individual gates
one at a time can be considerably larger.

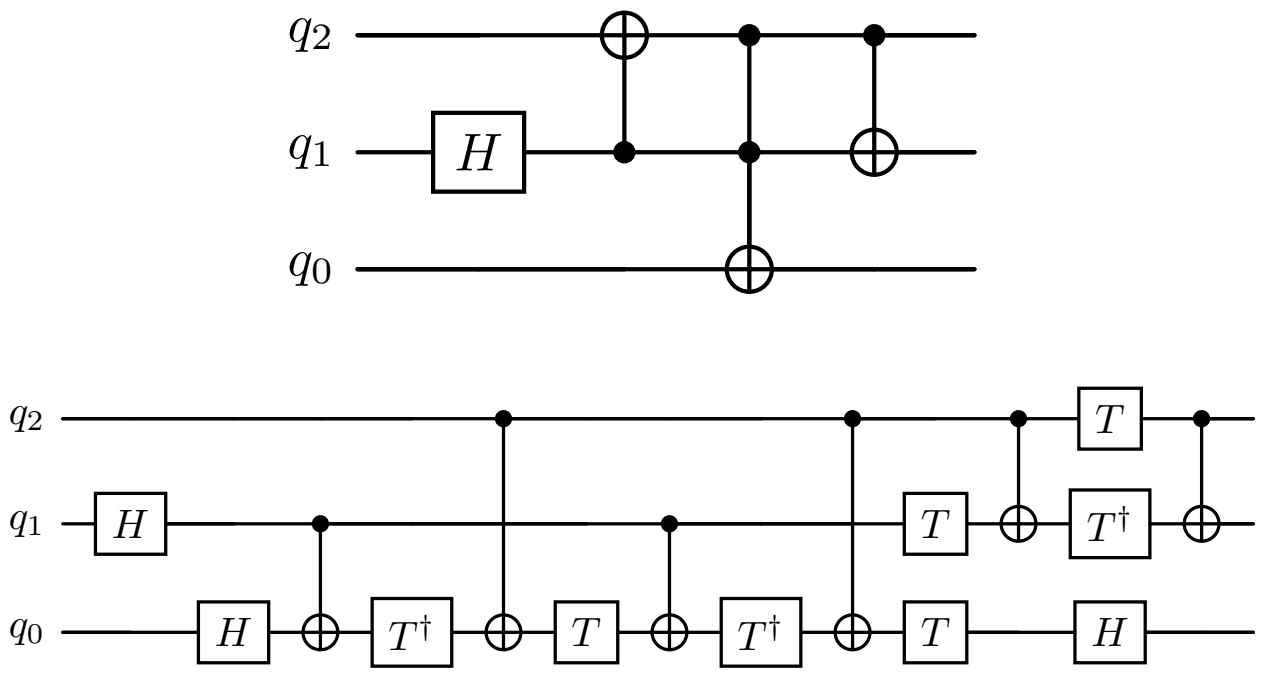
\begin{figure}[t]
\centering
\begin{quantikz}[column sep=0.5cm, row sep=0.35cm]
\lstick{$q_2$} & \qw      & \targ{}   & \ctrl{2} & \ctrl{1} & \qw \\
\lstick{$q_1$} & \gate{H} & \ctrl{-1} & \ctrl{1} & \targ{}  & \qw \\
\lstick{$q_0$} & \qw      & \qw       & \targ{}  & \qw      & \qw
\end{quantikz}

\vspace{2.5ex}

\resizebox{\columnwidth}{!}{%
\begin{quantikz}[column sep=0.28cm, row sep=0.35cm]
\lstick{$q_2$} & \qw & \qw & \qw & \qw & \ctrl{2} & \qw & \qw & \qw & \ctrl{2} & \qw & \ctrl{1} & \gate{T} & \ctrl{1} & \qw\\
\lstick{$q_1$} & \gate{H} & \qw & \ctrl{1} & \qw & \qw & \qw & \ctrl{1} & \qw & \qw & \gate{T} & \targ{} & \gate{T^\dagger} & \targ{} & \qw\\
\lstick{$q_0$} & \qw & \gate{H} & \targ{} & \gate{T^\dagger} & \targ{} & \gate{T} & \targ{} & \gate{T^\dagger} & \targ{} & \gate{T} & \qw & \gate{H} & \qw & \qw
\end{quantikz}}
\caption{The circuit pair from the reference example, redrawn from~\citet{burgholzer2020advanced}.
Top: the four-gate circuit $G$. Bottom: a sixteen-gate realization $G'$ of the
same functionality. The two circuits share
almost no structure, yet they implement the same unitary up to a global phase.}
\label{fig:app-refpair}
\end{figure}

\paragraph{Reference example.}
Both effects are visible on the three-qubit example of
\citet{burgholzer2020advanced} shown in Fig.~\ref{fig:app-refpair}, which we
use for the remainder of this appendix. The algorithmic circuit $G$ has four
gates, one of which is a doubly controlled NOT gate (of three qubits); the compiled circuit
$G'$ has sixteen gates, drawn from the elementary set
$\{H,T,T^{\dagger},\mathrm{CNOT}\}$, where $T=\mathrm{diag}(1,e^{i\pi/4})$.
The $4\times$ difference in size is almost entirely the cost of decomposing
the three-qubit gate, and the two circuits agree at no gate position
(which is precisely why a semantic equivalence check is needed). Following the reference, gates
are indexed from zero, so $G=g_0g_1g_2g_3$ and $G'=g'_0\cdots g'_{15}$. The
system matrix of either circuit is captured by a DD of seven nodes, but
constructing it gate by gate passes through intermediate DDs of up to nine
nodes, with an average of $5.95$.

\paragraph{Exploiting reversibility.}
If $G$ and $G'$ are equivalent, concatenating one with the inverse of the
other yields the identity:
\[
  G\cdot G'^{-1} \simeq G'^{-1}\cdot G \simeq G^{-1}\cdot G' \simeq G'\cdot G^{-1}\simeq I.
\]
Forming the concatenation
naively gains nothing, however. Treating $G\cdot G'^{-1}$ as a single
twenty-gate circuit and building its functionality from left to right means the
first four multiplications reconstruct the full seven-node DD of $G$ before
any cancellation can occur.

The benefit appears only when the associativity of the multiplications is
exploited and gates from the two circuits are \emph{interleaved}. Starting from
a DD $D$ initialised to the identity, gates of $G$ are applied by left
multiplication and gates of $G'$ as adjoints by right multiplication,
\begin{equation}
  D_t \leftarrow U(g)\,D_{t-1}
  \text{ or }
  D_t \leftarrow D_{t-1}\,U(g')^{\dagger},
  \label{eq:gig}
\end{equation}
so that growth caused by a gate of $G$ can be undone shortly afterward by
corresponding gates of
$G'$ \cite{burgholzer2020improved,burgholzer2020advanced}. On the reference
example, a well-chosen interleaving limits the DD to at most seven nodes,
with an average of $4.24$, compared to nine and $5.95$ for the separate construction.

\section{Baseline Application Schemes}
\label{app:schemes}

Continuing from the previous appendix, interleaving only helps if the gates cancel out well. Deciding when to
take a gate from $G$ and when to take one from $G'$, and which gate in each case, is the problem we address in this paper. Three baseline heuristics were proposed
by \citet{burgholzer2020improved} and elaborated
by \citet{burgholzer2020advanced}; they serve as our baselines. All three application schemes
traverse the circuits in a fixed linear order and decide only from \emph{which
side} the next gate is taken; they do not reorder gates within a circuit.

\paragraph{Naive alternation.}
Motivated by the degenerate case in which a circuit is checked against itself,
where alternating returns the DD to the identity after every pair, the \emph{naive}
scheme alternates strictly between the two circuits until the shorter one is
exhausted and then applies the remaining gates of the longer one in sequence. On
the reference example, this means four alternating pairs followed by the remaining
twelve gates from $G'$. The scheme works well when the two circuits
are structurally similar, but it degrades sharply when they are not: the longer the
unmatched tail, the further the DD drifts from the identity with nothing
left to bring it back. Since one circuit is normally much larger than the other when an
algorithmic circuit is compared against its compilation, this is the common case
rather than the exception.

\begin{table*}[!t]
\centering
\resizebox{\textwidth}{!}{%
\begin{tabular}{@{}l|*{21}{c}@{}}
\toprule
\textbf{Naive}
 & $\mathbb{I}$ & $g_0$ & $g'^{\dagger}_0$ & $g_1$ & $g'^{\dagger}_1$ & $g_2$ & $g'^{\dagger}_2$ & $g_3$ & $g'^{\dagger}_3$ & $g'^{\dagger}_4$ & $g'^{\dagger}_5$ & $g'^{\dagger}_6$ & $g'^{\dagger}_7$ & $g'^{\dagger}_8$ & $g'^{\dagger}_9$ & $g'^{\dagger}_{10}$ & $g'^{\dagger}_{11}$ & $g'^{\dagger}_{12}$ & $g'^{\dagger}_{13}$ & $g'^{\dagger}_{14}$ & $g'^{\dagger}_{15}$ \\
$|D_t|$
 & 3&3&3&4&3&5&5&5&6&6&7&7&7&5&5&4&3&3&3&3&3 \\
\midrule
\textbf{Proportional}
 & $\mathbb{I}$ & $g_0$ & $g'^{\dagger}_0$ & $g'^{\dagger}_1$ & $g'^{\dagger}_2$ & $g'^{\dagger}_3$ & $g_1$ & $g'^{\dagger}_4$ & $g'^{\dagger}_5$ & $g'^{\dagger}_6$ & $g'^{\dagger}_7$ & $g_2$ & $g'^{\dagger}_8$ & $g'^{\dagger}_9$ & $g'^{\dagger}_{10}$ & $g'^{\dagger}_{11}$ & $g_3$ & $g'^{\dagger}_{12}$ & $g'^{\dagger}_{13}$ & $g'^{\dagger}_{14}$ & $g'^{\dagger}_{15}$ \\
$|D_t|$
 & 3&3&3&4&4&5&4&4&7&7&7&7&5&5&4&4&3&3&3&3&3 \\
\midrule
\textbf{Lookahead}
 & $\mathbb{I}$ & $g_0$ & $g'^{\dagger}_0$ & $g_1$ & $g'^{\dagger}_1$ & $g'^{\dagger}_2$ & $g'^{\dagger}_3$ & $g'^{\dagger}_4$ & $g_2$ & $g_3$ & $g'^{\dagger}_5$ & $g'^{\dagger}_6$ & $g'^{\dagger}_7$ & $g'^{\dagger}_8$ & $g'^{\dagger}_9$ & $g'^{\dagger}_{10}$ & $g'^{\dagger}_{11}$ & $g'^{\dagger}_{12}$ & $g'^{\dagger}_{13}$ & $g'^{\dagger}_{14}$ & $g'^{\dagger}_{15}$ \\
$|D_t|$
 & 3&3&3&4&3&3&4&4&6&6&7&7&7&5&5&4&3&3&3&3&3 \\
\bottomrule
\end{tabular}}

\vspace{1.0ex}

\begin{tabular}{@{}lcc@{}}
\toprule
& Peak nodes & Avg.\ nodes \\
\midrule
Separate construction     & 9 & 5.95 \\
\midrule
Naive alternation         & 7 & 4.43 \\
Proportional interleaving & 7 & 4.33 \\
One-step lookahead        & 7 & 4.24 \\
\bottomrule
\end{tabular}
\caption{Gate application order and resulting DD size for the
three baseline schemes on the three-qubit reference pair ($|G|=4$, $|G'|=16$)
by \citet{burgholzer2020advanced}. Gates of $G'$ are applied as adjoints by right
multiplication. The identity on three qubits has three nodes, which is the
minimum any row can attain. The lower table shows the separate construction of the
two DDs for comparison. All data is re-reported
from \citet{burgholzer2020advanced}.}
\label{tab:app-trace}
\end{table*}

\paragraph{Proportional interleaving.}
To avoid a long unmatched sequence, the \emph{proportional} scheme first computes the ratio of the two
gate counts and then consumes gates in that proportion. On the
reference example, the ratio is $4$:$16=1$:$4$, so each gate of $G$ is followed by
exactly four gates of $G'$. Corresponding regions of the two circuits are
therefore reached at roughly the same time. Instead of fixing the ratio statically from the beginning, MQT QCEC recomputes the ratio in
every round from the gates that remain, which we follow. Either way, the ratio is derived purely
from gate counts and does not depend on
what is actually happening to the DD.

\paragraph{One-step lookahead.}
Rather than relying on the structure of the circuits, the \emph{lookahead} scheme uses the
DD itself. At each step, both candidate gates are applied tentatively; the branch
yielding the smaller DD is kept, and the other branch is discarded. The decision
is locally optimal but greedy, as it never looks more than one multiplication
ahead. Due to the evaluation of two alternatives in order to commit to one,
the number of multiplications is roughly doubled.

\paragraph{Behavior on the reference example.}
Table~\ref{tab:app-trace} gives the gate order chosen by each of the schemes for the example in Fig.~\ref{fig:app-refpair}, together
with the size of the DD after every multiplication, as reported
in \cite{burgholzer2020advanced}. Three observations are noteworthy.

First, each interleaving improves substantially over a separate
construction: DD-node peak at $7$ nodes instead of $9$, and all
three average below $4.5$ instead of $5.95$.

Second, the schemes reach almost identical averages: $4.24$ for \emph{lookahead}, $4.33$ for \emph{proportional}, $4.43$ for \emph{naive}.
An instance this small cannot distinguish them on the metric that
matters in practice.
Indeed, most of the gain comes from the
interleaving idea itself, not from the particular order of selecting the gates.
The differences reported in the main paper are of a
different order: the baseline schemes reach up to $1.2{\times}10^{4}$ DD nodes on
MQT Bench, whereas our learned policy uses $7.8$ DD nodes on average (maximum $40$).

Third, and most relevant to our motivation, the ranking is not stable. \emph{Lookahead}
attains the lowest average on this example, yet on the benchmark suite
by \citet{burgholzer2020advanced}, \emph{proportional} was the scheme
selected as the most efficient overall. Our own results (Table~1 in the main paper) show
the same instability across circuit families: \emph{lookahead} achieves the minimum peak
on both VQE families but averages 908 nodes on QAOA, where \emph{proportional}
averages 150, and \emph{naive} averages $1.2{\times}10^{3}$ nodes on both VQE
families.  No baseline scheme is reliable across the circuit families, which is the observation that motivates learning the scheme instead of
fixing it.

\section{MDP Observation Details}
\label{app:mdp-details}

\paragraph{Frontier board.}
The board $\mathbf{B}_t\in\mathbb{R}^{2\times W\times 14}$ has one row
per visible frontier gate of each circuit. Frontier gates are ordered
by the index of their first qubit (Qiskit's front-layer order), not by
their position in the circuit; the board always shows the first $W$ gates of each circuit even when more are executable, and the
remaining gates become visible as slots become available. Each row
encodes one frontier gate $g$ through three feature groups.

\emph{(i) Static features} (columns 0--6): a flag for Clifford membership,
a flag for parametric gates, the rotation axis of rotation gates, the arity, and the (normalized) qubit indices.

\emph{(ii) One-step lookahead} (``peeks'', columns 7--9), computed for
the first $K \le W$ candidates per circuit by hypothetically applying
the gate to $\dd_t$ and discarding the result:
\begin{align*}
  \Delta^{\log}(g) &= \ell\!\left(\lvert \dd_t \circ g \rvert\right)
                     - \ell\!\left(\lvert \dd_t \rvert\right), \\
  \Delta^{\mathrm{peak}}(g) &= \max\!\bigl(0,\;
        \ell\!\left(\lvert \dd_t \circ g \rvert\right) - \ell(P_t)\bigr), \\
  \Delta^{\tau}(g) &= \tau(\dd_t \circ g) - \tau(\dd_t),
\end{align*}
where $\ell(x) = \log(1+x)$, $P_t$ is the current peak node count, and
$\tau(\dd) = \lvert \operatorname{Tr}\dd \rvert / 2^n$ is the
normalized trace magnitude, which is invariant under global phase. For
a unitary operator, $\tau(\dd)=1$ iff $\dd$ represents
$e^{i\theta}\Id_{2^n}$ for some $\theta$. The feature
$\Delta^{\mathrm{peak}}$ is nonzero only when an action would create a
new memory peak for the current episode; hence, it expresses immediate memory risk.

\emph{(iii) Cross-frontier matching} (columns 10--13): a Boolean
exact-counterpart indicator (true if the same gate is present on the
opposite frontier), two weaker indicators (same qubit tuple and same
gate type anywhere on the opposite frontier), and a parametric distance
to the opposite gate that, for rotation gates, measures the angular
defect $d(\alpha, \alpha') = \bigl|\,(\alpha - \alpha' + \pi) \bmod 2\pi
- \pi\,\bigr| / \pi \in [0,1]$, which is $0$ for identical angles and
$1$ for angles that are $\pi$ apart or incompatible candidates. These
indicators identify potential cancellation opportunities; after one
matching gate is applied, the peeked features of its counterpart are
recomputed against the updated $\dd_t$ and capture its actual effect.

\paragraph{Global context.}
The global context $\mathbf{z}_t\in\mathbb{R}^{13}$ aggregates
information that cannot be associated with a single board row:
\emph{(i) DD statistics}: the current and peak log node counts, the
previous step's DD growth and trace change, and the current trace
score; \emph{(ii) episode progress}: the fractions of gates remaining
in each circuit, the normalized step count, and the circuit selected in
the previous step; and \emph{(iii) frontier summaries}: the number of
exact counterpart pairs, the fraction of gate signatures (gate type,
qubit tuple, and parameters) shared by the two frontiers, and the best
available $\Delta^{\mathrm{peak}}$ and $\Delta^{\tau}$ among the peeked
candidates. These summaries indicate how much matching structure is
present across the frontiers beyond the information provided by individual board rows.

\section{Additional Experimental Details}
\label{app:results}

\paragraph{Protocol.}
Every run has a wall-clock limit of 60\,s (300\,s at 32--64 qubits) and
a memory limit of $2{\times}10^4$ DD nodes; MQT QCEC runs have the same time
limit and no node limit. A run verifies a circuit pair if its final DD $\dd$
is the identity up to global phase or, to absorb rounding errors,
satisfies $1-\lvert\operatorname{Tr}\dd\rvert/2^n\le10^{-8}$; this threshold is taken from MQT QCEC.
The second test is needed only on a few
equivalent pairs with 7--20 qubits, where $\dd$ deviates by less
than $10^{-9}$ (a single wrong basis state would give at least
$2^{-19}$, which is larger).
This test does not return \textsf{equivalent} for any of 1{,}024 runs on
non-equivalent pairs. Peaks are averaged over verified runs and
times over all runs.
For \keeper{}, we aggregate its five policies (five runs
per circuit pair). The baseline schemes take each circuit's gates in circuit
order, as MQT QCEC does, and choose only the side ($\mathrm{L}$ or $\mathrm{R}$); the \emph{lookahead} scheme
builds the DDs of the two next gates in every step, and the others build
no peeks. The \emph{proportional} scheme is MQT QCEC's scheme, which
recomputes the interleaving ratio in every round from the remaining
gates; \emph{static proportional} fixes the ratio once from the total
gate counts. The variants marked \emph{qubit order} instead take the
first gate of \keeper{}'s frontier of the chosen side, i.e., the
executable gate with the lowest first qubit. Times are measured on the laptop of Section~\ref{sec:evaluation};
DD peaks do not depend on the machine (as the execution is deterministic).

\subsection{Seed Stability}

Table~\ref{tab:app-seeds} lists each trained policy. All five policies verify
every equivalent pair of both suites, their mean peaks differ by at most
0.06 nodes on MQT Bench and 0.2 nodes on the random circuit pairs, and their
maximum peaks on the random pairs range from 15 to 37 nodes.

\begin{table}[!t]
  \centering
  \footnotesize
  \setlength{\tabcolsep}{3pt}
  \begin{tabular}{l rrrr rrr}
    \toprule
    & \multicolumn{4}{c}{\textbf{MQT Bench (156 pairs)}} & \multicolumn{3}{c}{\textbf{Random (969 pairs)}} \\
    \cmidrule(lr){2-5}\cmidrule(lr){6-8}
    \textbf{Seed} & \textbf{Verified} & \textbf{Mean} & \textbf{Max} & \textbf{Time} & \textbf{Verified} & \textbf{Mean} & \textbf{Max} \\
    \midrule
    1525 & 156/156 & 7.81 & 40 & 170\,ms & 969/969 & 5.71 & 32 \\
2024 & 156/156 & 7.84 & 40 & 163\,ms & 969/969 & 5.54 & 21 \\
314 & 156/156 & 7.81 & 40 & 164\,ms & 969/969 & 5.74 & 37 \\
7777 & 156/156 & 7.87 & 40 & 168\,ms & 969/969 & 5.57 & 15 \\
9999 & 156/156 & 7.81 & 40 & 154\,ms & 969/969 & 5.61 & 22 \\
 
    \bottomrule
  \end{tabular}
  \caption{Per-policy results on the equivalent circuit pairs: verified pairs,
  mean and maximum peak DD nodes, and mean time per pair.}
  \label{tab:app-seeds}
\end{table}

\subsection{Same-Information Baselines and Optimality}

The non-learned application schemes \emph{Greedy} and \emph{Beam search} see the same candidates and peeks
and run in the same environment as \keeper{}. \emph{Greedy} applies, among the $2K$
peeked candidates, the one with the smallest $\Delta^{\mathrm{peak}}$,
breaking ties by the smallest $\Delta^{\log}$ and then the largest
$\Delta^{\tau}$. \emph{Beam search} keeps the $B$ best partial schedules,
ordered by their peak so far and then by their current DD size, and
expands the first $K=4$ executable gates of each circuit for each kept
schedule. The \emph{exact} minimum peak over all dependency-respecting
schedules is computed by a bottleneck (minimax) Dijkstra search over
pairs of consumed circuit prefixes; since the DD of a state depends only
on the two prefixes, each state costs one multiplication. Within 300\,s,
this search succeeds for all 32 equivalent MQT Bench pairs with at most
5 qubits.

Table~\ref{tab:app-sameinfo} compares all schemes on the three
equivalent suites, and Table~\ref{tab:app-opt} shows the optimality gaps.
Taking the gates in qubit order lowers the peaks of the baseline schemes,
most visibly on the random circuit pairs (\emph{lookahead}: mean 6.5 and maximum 46
instead of 39 and 1{,}072); \keeper{} still achieves the smallest mean and
maximum there. Greedy and beam search are as good as \keeper{} on MQT Bench and at
21--30 qubits, but have larger worst cases on the random pairs (94 and
44 vs.\ 37 nodes). Beam search pays for its breadth: on MQT Bench, it
performs 1{,}676, 3{,}383, and 6{,}811 DD multiplications per pair on
average for $B=2,4,8$, against 1{,}298 for \keeper{} (190 applied gates
and 1{,}107 peeks) and 1{,}102 for greedy, and keeps $B$ DDs alive.
Table~\ref{tab:app-memory} also counts the DDs built while peeking:
\keeper{} never builds a DD larger than 118 nodes, whereas
\emph{lookahead}, which multiplies both candidate gates in every step,
builds DDs with up to 65{,}582 nodes on MQT Bench.

\begin{table*}[!t]
  \centering
  \footnotesize
  \begin{tabular}{l rrr rrr rrr}
    \toprule
    & \multicolumn{3}{c}{\textbf{MQT Bench (156 pairs)}} & \multicolumn{3}{c}{\textbf{Random (969 pairs)}}
    & \multicolumn{3}{c}{\textbf{21--30 qubits (80 pairs)}} \\
    \cmidrule(lr){2-4}\cmidrule(lr){5-7}\cmidrule(lr){8-10}
    \textbf{Scheduler} & \textbf{Verified} & \textbf{Mean} & \textbf{Max} & \textbf{Verified} & \textbf{Mean}
    & \textbf{Max} & \textbf{Verified} & \textbf{Mean} & \textbf{Max} \\
    \midrule
    \keeper{} & 780/780 & 7.8 & 40 & 4845/4845 & 5.6 & 37 & 400/400 & 16 & 118 \\
Greedy & 156/156 & 7.7 & 40 & 969/969 & 5.8 & 94 & 80/80 & 13 & 60 \\
Beam ($B=2$) & 156/156 & 8.1 & 40 & -- & -- & -- & -- & -- & -- \\
Beam ($B=4$) & 156/156 & 8.1 & 40 & 969/969 & 8.3 & 44 & 80/80 & 15 & 60 \\
Beam ($B=8$) & 156/156 & 8.1 & 40 & -- & -- & -- & -- & -- & -- \\
Lookahead & 152/156 & 97 & 7678 & 969/969 & 39 & 1072 & 73/80 & 79 & 2660 \\
Proportional & 156/156 & 61 & 1382 & 969/969 & 46 & 930 & 78/80 & 769 & 10932 \\
Static proportional & 153/156 & 170 & 5470 & 969/969 & 46 & 926 & 70/80 & 188 & 3065 \\
Naive & 118/156 & 287 & 11606 & 969/969 & 101 & 3525 & 50/80 & 35 & 104 \\
\midrule
Lookahead, qubit order & 153/156 & 67 & 7678 & 969/969 & 6.5 & 46 & 79/80 & 29 & 1134 \\
Proportional, qubit order & 156/156 & 45 & 1382 & 969/969 & 9.1 & 54 & 78/80 & 724 & 10932 \\
Static prop., qubit order & 153/156 & 159 & 5470 & 969/969 & 12 & 92 & 70/80 & 131 & 1134 \\
Naive, qubit order & 118/156 & 287 & 11606 & 969/969 & 91 & 3524 & 50/80 & 35 & 104 \\
 
    \bottomrule
  \end{tabular}
  \caption{Learned and non-learned schemes on the equivalent suites
  (no \prepro{}): verified runs and mean and maximum peak DD nodes.
  \keeper{} has five runs per circuit pair; beam search with $B\in\{2,8\}$ was
  run on MQT Bench only.}
  \label{tab:app-sameinfo}
\end{table*}

\begin{table}[!t]
  \centering
  \footnotesize
  \setlength{\tabcolsep}{2.2pt}
  \begin{tabular}{l rrrr}
    \toprule
    \textbf{Scheduler} & \textbf{Runs} & \textbf{Optimal} & \textbf{Mean gap} & \textbf{Max gap} \\
    \midrule
    \keeper{} & 160 & 77.5\% & 0.44 & 4 \\
Greedy & 32 & 81.2\% & 0.41 & 4 \\
Beam ($B=2$) & 32 & 78.1\% & 0.44 & 4 \\
Beam ($B=4$) & 32 & 81.2\% & 0.41 & 4 \\
Beam ($B=8$) & 32 & 84.4\% & 0.38 & 4 \\
Lookahead & 32 & 78.1\% & 0.50 & 4 \\
Proportional & 32 & 53.1\% & 1.16 & 4 \\
Static proportional & 32 & 40.6\% & 1.59 & 6 \\
Naive & 32 & 28.1\% & 20.00 & 338 \\
\midrule
Lookahead, qubit order & 32 & 81.2\% & 0.41 & 4 \\
Proportional, qubit order & 32 & 53.1\% & 1.06 & 4 \\
Static prop., qubit order & 32 & 40.6\% & 1.59 & 6 \\
Naive, qubit order & 32 & 28.1\% & 19.97 & 338 \\
 
    \bottomrule
  \end{tabular}
  \caption{Gap to the minimum peak over all schemes on the 32
  equivalent MQT Bench pairs with at most 5 qubits, in DD nodes.}
  \label{tab:app-opt}
\end{table}

\begin{table}[!t]
  \centering
  \footnotesize
  \setlength{\tabcolsep}{4pt}
  \begin{tabular}{ll rr rr}
    \toprule
    & & \multicolumn{2}{c}{\textbf{Retained}} & \multicolumn{2}{c}{\textbf{Incl.\ peeks}} \\
    \cmidrule(lr){3-4}\cmidrule(lr){5-6}
    \textbf{Suite} & \textbf{Scheduler} & \textbf{Mean} & \textbf{Max} & \textbf{Mean} & \textbf{Max} \\
    \midrule
    MQT Bench & \keeper{} & 7.8 & 40 & 9.9 & 40 \\
 & Greedy & 7.7 & 40 & 10.0 & 40 \\
 & Lookahead & 97 & 7678 & 744 & 65{,}582 \\
Random & \keeper{} & 5.6 & 37 & 10 & 97 \\
 & Greedy & 5.8 & 94 & 11 & 94 \\
 & Lookahead & 39 & 1072 & 51 & 1{,}914 \\
21--30 qubits & \keeper{} & 16 & 118 & 18 & 118 \\
 & Greedy & 13 & 60 & 16 & 60 \\
 & Lookahead & 79 & 2660 & 337 & 19{,}617 \\
 
    \bottomrule
  \end{tabular}
  \caption{Peak DD nodes along the chosen scheme (retained) and over
  all DDs built, including the hypothetical DDs of peeks (verified
  runs).}
  \label{tab:app-memory}
\end{table}

\subsection{Comparison with MQT QCEC}

We run MQT QCEC~3.5.0 in three configurations: its default, which runs
the alternating DD checker (proportional scheme), the simulation
checker, and the ZX-calculus checker in parallel; the default without
the ZX checker; and the alternating DD checker only. All configurations use QCEC's
circuit optimizations. Table~\ref{tab:app-qcec} reports the results
per family. The default returns no verdict within 60\,s on 16-qubit
QAOA, which the other configurations verify (on all circuit pairs). As QCEC does not expose DD sizes, we run its
proportional scheme in our backend, where it reaches mean peaks of 249
nodes on QNN, 150 on QAOA, and 36 on VQE-SU2.

\begin{table*}[!t]
  \centering
  \footnotesize
  \begin{tabular}{l r rrr r rr rr r}
    \toprule
    & & \multicolumn{4}{c}{\textbf{MQT QCEC}} & \multicolumn{2}{c}{\textbf{Proportional}} & \multicolumn{3}{c}{\textbf{\keeper{}}} \\
    \cmidrule(lr){3-6}\cmidrule(lr){7-8}\cmidrule(lr){9-11}
    \textbf{Family} & \textbf{Pairs} & \textbf{Default} & \textbf{No ZX} & \textbf{DD only} & \textbf{Time}
    & \textbf{Mean} & \textbf{Max} & \textbf{Mean} & \textbf{Max} & \textbf{Time} \\
    \midrule
    DJ & 19 & 19/19 & 19/19 & 19/19 & 12\,ms & 22 & 40 & 22 & 40 & 84\,ms \\
GHZ & 19 & 19/19 & 19/19 & 19/19 & 12\,ms & 6.3 & 7 & 3.0 & 3 & 17\,ms \\
BV & 19 & 19/19 & 19/19 & 19/19 & 12\,ms & 4.9 & 6 & 4.0 & 8 & 56\,ms \\
W-State & 19 & 19/19 & 19/19 & 19/19 & 12\,ms & 15 & 26 & 13 & 39 & 85\,ms \\
QNN & 19 & 19/19 & 19/19 & 19/19 & 12\,ms & 249 & 1382 & 6.7 & 15 & 198\,ms \\
GraphState & 3 & 3/3 & 3/3 & 3/3 & 11\,ms & 3.0 & 3 & 3.4 & 4 & 19\,ms \\
QAOA & 19 & 18/19 & 19/19 & 19/19 & 19\,ms & 150 & 846 & 6.3 & 7 & 311\,ms \\
QFT-Ent. & 1 & 1/1 & 1/1 & 1/1 & 11\,ms & 6.0 & 6 & 6.0 & 6 & 16\,ms \\
VQE-SU2 & 19 & 19/19 & 19/19 & 19/19 & 15\,ms & 36 & 94 & 4.2 & 6 & 288\,ms \\
VQE-RealAmp & 19 & 19/19 & 19/19 & 19/19 & 12\,ms & 16 & 30 & 4.1 & 6 & 245\,ms \\
\midrule
\textbf{All} & 156 & 155/156 & 156/156 & 156/156 & 12\,ms & 61 & 1382 & 7.8 & 40 & 94\,ms \\
 
    \bottomrule
  \end{tabular}
  \caption{MQT QCEC on the 156 equivalent MQT Bench pairs: verified pairs
  per configuration and median time of the default. \emph{Proportional}
  is QCEC's scheme in our backend; for the latter and \keeper{}, the table shows the peaks in DD nodes. For \keeper{}, the last column shows the median time.}
  \label{tab:app-qcec}
\end{table*}

\subsection{Preprocessing}
\label{app:cluster}

\paragraph{Why blocking is needed.}
Consider the circuit $G=\mathrm{CX}_{0,1};\,\mathrm{CZ}_{0,1};\,\mathrm{CX}_{0,1}$
and $G'=\mathrm{CX}_{1,0};\,\mathrm{CZ}_{0,1};\,\mathrm{CX}_{1,0}$,
which are not equivalent. Without blocking, the anchor pass fails to
match the first CX gates, skips them, matches the two CZ gates, and
removes them. The remaining partial circuits are then equivalent
($\mathrm{CX}_{0,1}\mathrm{CX}_{0,1}$ and
$\mathrm{CX}_{1,0}\mathrm{CX}_{1,0}$), and thus would lead to an \textsf{equivalent} verdict. The same happens when the middle gates are
a CX or an $R_Z$ on the target. With blocking, the failed match blocks
qubits 0 and 1, no cluster is removed, and the pair is passed on
unchanged.

\paragraph{Bounds.}
Table~\ref{tab:app-cluster-bounds} varies one bound at a time.
Coverage depends mainly on $\nu$ and $\mu$: $\nu=1$, $\mu=2$, and
$\mu=3$ certify 98, 101, and 124 pairs and $\nu=n$ certifies 123, whereas
$\nu=5$ and other values of $\kappa_1$ and $\kappa_2$ certify the same
126 pairs. No setting
certifies a non-equivalent pair or leads to a wrong verdict
downstream. With the default bounds, \prepro{} also certifies none of
the 95 mutants. The version without blocking certifies the same 126 pairs
and removes the same share of gates.

\begin{table}[!t]
  \centering
  \footnotesize
  \setlength{\tabcolsep}{4pt}
  \begin{tabular}{l rrrr}
    \toprule
    \textbf{Setting} & \textbf{Certified} & \textbf{Removed} & \textbf{False} & \textbf{Wrong} \\
    \midrule
    Default & 126/156 & 68.4 & 0/29 & 0 \\
$\kappa_1=1$ & 126/156 & 68.4 & 0/29 & 0 \\
$\kappa_1=3$ & 126/156 & 68.4 & 0/29 & 0 \\
$\kappa_2=2$ & 126/156 & 68.4 & 0/29 & 0 \\
$\kappa_2=4$ & 126/156 & 68.4 & 0/29 & 0 \\
$\mu=2$ & 101/156 & 65.6 & 0/29 & 0 \\
$\mu=3$ & 124/156 & 68.2 & 0/29 & 0 \\
$\nu=1$ & 98/156 & 65.3 & 0/29 & 0 \\
$\nu=5$ & 126/156 & 68.4 & 0/29 & 0 \\
$\nu=n$ & 123/156 & 68.1 & 0/29 & 0 \\
Without blocking & 126/156 & 68.4 & 0/29 & 0 \\
 
    \bottomrule
  \end{tabular}
  \caption{\prepro{} bounds on MQT Bench (default $\kappa_1=2$,
  $\kappa_2=3$, $\mu=4$, $\nu=3$; one bound changed per row): certified
  equivalent pairs, percentage of their gates removed, certificates on
  the 29 non-equivalent pairs, and wrong verdicts of the downstream
  checker (greedy) on all 185 pairs. \emph{Without blocking}: the same
  rule without the blocking step.}
  \label{tab:app-cluster-bounds}
\end{table}

\paragraph{\prepro{} with every application scheme.}
Table~\ref{tab:app-cluster-sched} applies \prepro{} before each
application scheme. It reduces every median time to 8--9\,ms, since 126 pairs
need no DD, and lets \emph{static proportional} and \emph{naive} verify
3 and 26 more pairs. On the 30 remaining pairs (12 BV and 18 QAOA),
\keeper{} achieves the smallest DDs (mean 5.5, maximum 7 nodes), whereas
\emph{lookahead} reaches 7{,}678 nodes.

\begin{table*}[!t]
  \centering
  \footnotesize
  \setlength{\tabcolsep}{4pt}
  \begin{tabular}{l rrrrr rrrrr}
    \toprule
    & \multicolumn{5}{c}{\textbf{Without \prepro{}}} & \multicolumn{5}{c}{\textbf{With \prepro{}}} \\
    \cmidrule(lr){2-6}\cmidrule(lr){7-11}
    \textbf{Scheduler} & \textbf{Verified} & \textbf{Mean} & \textbf{Max} & \textbf{Mean time} & \textbf{Median time}
    & \textbf{Verified} & \textbf{Mean} & \textbf{Max} & \textbf{Mean time} & \textbf{Median time} \\
    \midrule
    \keeper{} & 780/780 & 7.8 & 40 & 164\,ms & 94\,ms & 780/780 & 5.5 & 7 & 58\,ms & 9\,ms \\
Greedy & 156/156 & 7.7 & 40 & 108\,ms & 69\,ms & 156/156 & 5.9 & 10 & 44\,ms & 9\,ms \\
Lookahead & 152/156 & 97 & 7678 & 531\,ms & 44\,ms & 152/156 & 526 & 7678 & 482\,ms & 8\,ms \\
Proportional & 156/156 & 61 & 1382 & 47\,ms & 33\,ms & 156/156 & 96 & 846 & 23\,ms & 9\,ms \\
Static proportional & 153/156 & 170 & 5470 & 48\,ms & 33\,ms & 156/156 & 110 & 692 & 24\,ms & 9\,ms \\
Naive & 118/156 & 287 & 11606 & 87\,ms & 30\,ms & 144/156 & 990 & 11606 & 50\,ms & 9\,ms \\
 
    \bottomrule
  \end{tabular}
  \caption{Each scheme without and with \prepro{} on the 156
  equivalent MQT Bench pairs. With \prepro{}, peaks are over the runs
  that build a DD; times include preprocessing.}
  \label{tab:app-cluster-sched}
\end{table*}

\paragraph{Other suites.}
How much \prepro{} removes depends on how well compilation preserves
the order of two-qubit interactions. With the default bounds, \prepro{}
certifies 152 of the 196 circuit pairs compiled at Qiskit optimization levels
0--3, 28 of the 36 pairs with 32--64 qubits (all except BV and QAOA),
42 of the 98 TKET pairs, 56 of the 147 pairs with other gate sets, and
332 of the 969 random pairs. On routed devices, it certifies only 54 of
343 pairs and removes 7.6\% of the gates, because the inserted SWAP
gates change which two-qubit gates align. Exact unitary checks of 320 remaining circuit pairs from the compiler,
gate-set, and device suites found no case that differs in
equivalence from its input pair.

\subsection{Non-Equivalent Mutants}

Table~\ref{tab:app-mut} lists the mutation operators. They are applied
to the compiled circuits of all ten families with 6, 12, and 18 qubits
(QFT-Entangled: 6 and 12); the angle shifts to BV and QAOA with 6 and
12 qubits. The 34 mutants with at most 10 qubits are non-equivalent by
exact unitary comparison, the larger ones by construction.
Table~\ref{tab:app-mut-outcome} reports the outcome per method and
Table~\ref{tab:app-mut-op} per operator. All DD schemes decide
73.7--76.8\% of the runs and none returns \textsf{equivalent}. The 21
timeouts of \keeper{} stop at a median of 5{,}406 DD nodes (minimum
106), and the policy accounts for a negligible share of their time. For nine mutants, no
tool was able to decide: the 18-qubit QAOA, VQE-RealAmp, and VQE-SU2
pairs with one or three deleted gates or a swapped CX. QCEC's
simulation checker refutes 86 mutants (median 11\,ms) and fails with an
error on eight;
running it before \keeper{} decides 90.5\% of the runs.

\begin{table}[!t]
  \centering
  \footnotesize
  \begin{tabular}{l p{5.2cm}}
    \toprule
    \textbf{Operator} & \textbf{Description} \\
    \midrule
    Delete $k$ & Delete $k\in\{1,3\}$ random gates of the compiled
      circuit, chosen among its CX gates if it has at least $k$. \\
    Swap & Swap the qubit arguments of one random CX gate. \\
    $R_Z$ shift & Add $\varepsilon\in\{10^{-1}\pi,10^{-2}\pi\}$ to every
      $R_Z$ angle of the compiled circuit. \\
    \bottomrule
  \end{tabular}
  \caption{Mutation operators.}
  \label{tab:app-mut}
\end{table}

\begin{table}[!t]
  \centering
  \footnotesize
  \setlength{\tabcolsep}{3pt}
  \begin{tabular}{l rrrrr}
    \toprule
    \textbf{Method} & \textbf{Runs} & \textbf{NEQ} & \textbf{Nodes} & \textbf{Time} & \textbf{False} \\
    \midrule
    \keeper{} & 475 & 76.4\% & 19.2\% & 4.4\% & 0 \\
Greedy & 95 & 76.8\% & 17.9\% & 5.3\% & 0 \\
Beam ($B=2$) & 95 & 76.8\% & 15.8\% & 7.4\% & 0 \\
Beam ($B=4$) & 95 & 76.8\% & 11.6\% & 11.6\% & 0 \\
Beam ($B=8$) & 95 & 76.8\% & 5.3\% & 17.9\% & 0 \\
Lookahead & 95 & 75.8\% & 20.0\% & 4.2\% & 0 \\
Proportional & 95 & 75.8\% & 24.2\% & 0.0\% & 0 \\
Static proportional & 95 & 74.7\% & 25.3\% & 0.0\% & 0 \\
Naive & 95 & 74.7\% & 25.3\% & 0.0\% & 0 \\
\keeper{} \& \prepro{} & 475 & 76.8\% & 19.4\% & 3.8\% & 0 \\
\midrule
Lookahead, qubit order & 95 & 76.8\% & 22.1\% & 1.1\% & 0 \\
Proportional, qubit order & 95 & 75.8\% & 22.1\% & 2.1\% & 0 \\
Static prop., qubit order & 95 & 73.7\% & 23.2\% & 3.2\% & 0 \\
Naive, qubit order & 95 & 74.7\% & 25.3\% & 0.0\% & 0 \\
\midrule
MQT QCEC (default) & 95 & 80.0\% & -- & 20.0\% & 0 \\
MQT QCEC (no ZX) & 95 & 80.0\% & -- & 20.0\% & 0 \\
MQT QCEC (simulation) & 95 & 90.5\% & -- & 1.1\% & 0 \\
 
    \bottomrule
  \end{tabular}
  \caption{Outcomes on the 95 mutants: share of runs returning
  \textsf{not equivalent}, stopped at the node limit or at the time
  limit, and runs returning \textsf{equivalent}. MQT QCEC has no node
  limit.}
  \label{tab:app-mut-outcome}
\end{table}

\begin{table}[!t]
  \centering
  \footnotesize
  \setlength{\tabcolsep}{4pt}
  \begin{tabular}{l rrrr}
    \toprule
    \textbf{Operator} & \textbf{Mutants} & \textbf{\keeper{}} & \textbf{QCEC} & \textbf{Simulation} \\
    \midrule
    Delete 1 gate & 29 & 79.3\% & 24/29 & 26/29 \\
Delete 3 gates & 29 & 75.2\% & 23/29 & 26/29 \\
Swap CX arguments & 29 & 75.2\% & 23/29 & 26/29 \\
$R_Z$ shift $10^{-1}\pi$ & 4 & 75.0\% & 3/4 & 4/4 \\
$R_Z$ shift $10^{-2}\pi$ & 4 & 75.0\% & 3/4 & 4/4 \\
 
    \bottomrule
  \end{tabular}
  \caption{Mutants refuted per operator: share of \keeper{} runs and
  number of mutants for MQT QCEC (default) and its simulation checker.}
  \label{tab:app-mut-op}
\end{table}

\subsection{Width Extrapolation}

\paragraph{21--30 qubits.}
We use the MQT Bench files of nine families with 21--30 qubits
(Table~\ref{tab:app-extrap}); the GraphState pairs of these sizes are
non-equivalent like the smaller ones. For five QAOA pairs, the
reference run of MQT QCEC timed out. All trained policies verify every circuit pair,
although the frontier exceeds $W=20$ in 6.7\% of the steps
(Table~\ref{tab:app-trunc}). MQT QCEC's default fails on five QAOA
pairs with 25--30 qubits, which it verifies without the ZX checker.

\begin{table*}[!t]
  \centering
  \footnotesize
  \begin{tabular}{l r rrr rr rrr rr}
    \toprule
    & & \multicolumn{3}{c}{\textbf{\keeper{}}} & \multicolumn{2}{c}{\textbf{Greedy}}
    & \multicolumn{5}{c}{\textbf{Verified}} \\
    \cmidrule(lr){3-5}\cmidrule(lr){6-7}\cmidrule(lr){8-12}
    \textbf{Family} & \textbf{Pairs} & \textbf{Verified} & \textbf{Mean} & \textbf{Max} & \textbf{Mean} & \textbf{Max}
    & \textbf{Lookah.} & \textbf{Prop.} & \textbf{Naive} & \textbf{QCEC} & \textbf{No ZX} \\
    \midrule
    DJ & 10 & 50/50 & 51 & 60 & 51 & 60 & 10/10 & 10/10 & 10/10 & 10/10 & 10/10 \\
GHZ & 10 & 50/50 & 3.0 & 3 & 3.0 & 3 & 10/10 & 10/10 & 10/10 & 10/10 & 10/10 \\
BV & 10 & 50/50 & 11 & 21 & 4.0 & 4 & 10/10 & 10/10 & 10/10 & 10/10 & 10/10 \\
W-State & 10 & 50/50 & 40 & 118 & 28 & 32 & 10/10 & 10/10 & 10/10 & 10/10 & 10/10 \\
QNN & 10 & 50/50 & 8.8 & 17 & 5.5 & 6 & 10/10 & 8/10 & 10/10 & 10/10 & 10/10 \\
QAOA & 10 & 50/50 & 6.5 & 27 & 6.2 & 8 & 3/10 & 10/10 & 0/10 & 5/10 & 10/10 \\
VQE-SU2 & 10 & 50/50 & 4.2 & 5 & 4.0 & 4 & 10/10 & 10/10 & 0/10 & 10/10 & 10/10 \\
VQE-RealAmp & 10 & 50/50 & 4.2 & 5 & 4.0 & 4 & 10/10 & 10/10 & 0/10 & 10/10 & 10/10 \\
\midrule
\textbf{All} & 80 & 400/400 & 16 & 118 & 13 & 60 & 73/80 & 78/80 & 50/80 & 75/80 & 80/80 \\
 
    \bottomrule
  \end{tabular}
  \caption{Equivalent MQT Bench pairs with 21--30 qubits, beyond the
  training range: \keeper{} runs verified and peak DD nodes, greedy
  peaks, and pairs verified by the baseline schemes and MQT QCEC (default
  and without ZX checker).}
  \label{tab:app-extrap}
\end{table*}

\paragraph{32--64 qubits.}
We generate the algorithm-level circuits of nine families with 32, 40,
48, and 64 qubits with MQT Bench and compile them in the same fashion as the original benchmarks (Qiskit optimization level~3 to $\{R_Z,\sqrt{X},X,\mathrm{CX}\}$),
appending the final qubit permutation of the compiler so that each
circuit pair is equivalent. Table~\ref{tab:app-scale} shows that every policy
verifies every pair, taking a median of 5.7\,s on QAOA and 15\,s for
64-qubit QAOA. MQT QCEC's default verifies no QAOA pair within 300\,s, and moreover,
its configuration without ZX checker misses the 64-qubit one; its
alternating checker with circuit optimizations turned off verifies all
four, but only two of the four QNN pairs. QCEC's scheme in our backend
fails on all QNN pairs, three VQE-SU2 pairs, and the 64-qubit QAOA pair. Greedy builds smaller
DDs than \keeper{} on BV and W-State.

\begin{table*}[!t]
  \centering
  \footnotesize
  \setlength{\tabcolsep}{4.5pt}
  \begin{tabular}{l rrr rr rrr rrr r}
    \toprule
    & \multicolumn{3}{c}{\textbf{\keeper{}}} & \multicolumn{2}{c}{\textbf{Greedy}}
    & \multicolumn{3}{c}{\textbf{Proportional}} & \multicolumn{3}{c}{\textbf{MQT QCEC verified}} & \\
    \cmidrule(lr){2-4}\cmidrule(lr){5-6}\cmidrule(lr){7-9}\cmidrule(lr){10-12}
    \textbf{Family} & \textbf{Verified} & \textbf{Mean} & \textbf{Max} & \textbf{Mean} & \textbf{Max}
    & \textbf{Verified} & \textbf{Mean} & \textbf{Max} & \textbf{Default} & \textbf{No ZX} & \textbf{DD, no opt.}
    & \textbf{Time} \\
    \midrule
    DJ & 20/20 & 92 & 128 & 92 & 128 & 4/4 & 92 & 128 & 4/4 & 4/4 & 4/4 & 0.4\,s \\
GHZ & 20/20 & 3.0 & 3 & 3.0 & 3 & 4/4 & 7.0 & 7 & 4/4 & 4/4 & 4/4 & 0.0\,s \\
BV & 20/20 & 25 & 62 & 4.0 & 4 & 4/4 & 8.0 & 9 & 4/4 & 4/4 & 4/4 & 0.2\,s \\
W-State & 20/20 & 111 & 254 & 48 & 66 & 4/4 & 58 & 81 & 4/4 & 4/4 & 4/4 & 0.5\,s \\
QNN & 20/20 & 9.8 & 20 & 5.2 & 6 & 0/4 & -- & -- & 4/4 & 4/4 & 2/4 & 0.8\,s \\
GraphState & 20/20 & 4.5 & 9 & 3.2 & 4 & 4/4 & 28 & 47 & 4/4 & 4/4 & 4/4 & 0.3\,s \\
QAOA & 20/20 & 24 & 124 & 7.2 & 8 & 3/4 & 4.8k & 8994 & 0/4 & 3/4 & 4/4 & 5.7\,s \\
VQE-SU2 & 20/20 & 4.5 & 8 & 4.0 & 4 & 1/4 & 5.5k & 5464 & 4/4 & 4/4 & 4/4 & 1.4\,s \\
VQE-RealAmp & 20/20 & 4.4 & 7 & 4.0 & 4 & 4/4 & 734 & 2048 & 4/4 & 4/4 & 4/4 & 1.2\,s \\
 
    \bottomrule
  \end{tabular}
  \caption{MQT Bench circuits with 32, 40, 48, and 64 qubits (four pairs
  per family, 300\,s limit): verified runs and pairs, peak DD nodes, and
  median \keeper{} time per pair. \emph{DD, no opt.}: QCEC's alternating
  checker without its circuit optimizations.}
  \label{tab:app-scale}
\end{table*}

\subsection{Random Circuits}

Each algorithm-level circuit has $n\in[4,30]$ qubits and 12--50 gates.
Each gate is a two-qubit gate (CX, CZ, or $R_{ZZ}$ with a uniformly
random angle) on a uniformly random, not necessarily adjacent, qubit
pair with probability 0.10 or 0.25 (low or medium entanglement, half of
the circuits each); otherwise, it acts on a random qubit and is an $R_X$,
$R_Y$, or $R_Z$ rotation with a uniformly random angle with probability
0.75 and one of $H$, $X$, $S$, $T$ otherwise. Each circuit is compiled
to $\{R_Z,\sqrt{X},X,\mathrm{CX}\}$ at optimization level~3. Of 1{,}000
generated pairs, we evaluate the 969 that MQT QCEC confirmed as
equivalent. Every learned policy verifies all of them
(Table~\ref{tab:app-sameinfo}); with \prepro{}, the mean peak drops to
3.9 nodes (maximum 21), as \prepro{} certifies 332 pairs and removes
57\% of all gates. Fig.~\ref{fig:app-random-time} in the main text shows the running
time: 91\,ms per pair for \keeper{} on average (39\,ms with \prepro{}),
against 30--32\,ms for \emph{naive} and \emph{proportional}, 116\,ms for
\emph{lookahead}, and 11.5\,ms for MQT QCEC's alternating checker, which verifies all 969 pairs, as does
the default without ZX checker; with ZX checker, the default returns no verdict on 33
pairs.

\subsection{Distribution Shift}

All shifted suites start from the MQT Bench algorithm-level circuits of
the ten families with 4, 8, 12, 16, and 20 qubits (QFT-Entangled: up to
16), i.e., 49 circuits per target. For optimization levels and gate
sets, each circuit is compiled by Qiskit. For devices, we compile at
optimization level~3 onto an $n$-qubit coupling map with the device's
native gates: a connected piece of IBM's heavy-hex lattice \citep{chamberland2020topological} with
$\{R_Z,\sqrt{X},X\}$ and CX (Falcon), ECR (Eagle), or CZ (Heron); a ring
with ECR (OQC); a grid with $\{R_X,R_Z,\mathrm{CZ}\}$ (Rigetti); all-to-all
connectivity with $\{R_{XX},R_Z,R_Y,R_X\}$ (IonQ); and a line with
$\{R_Z,\sqrt{X},X,\mathrm{CX}\}$. TKET applies FullPeepholeOptimise
(without SWAP removal) or SynthesiseTket and rebases to
$\{R_Z,\sqrt{X},X,\mathrm{CX}\}$. We append the compiler's final qubit
permutation, so each pair is equivalent as unitaries; pairs with at
most 10 qubits are checked exactly. ECR and $R_{XX}$ never occur in
training; we added their gate features for these experiments.
Table~\ref{tab:app-shift} gives the results per target.

\begin{table*}[!t]
  \centering
  \footnotesize
  \setlength{\tabcolsep}{5pt}
  \begin{tabular}{l r rrrrrr rrrr}
    \toprule
    & & \multicolumn{6}{c}{\textbf{Verified}} & \multicolumn{4}{c}{\textbf{Mean peak (common pairs)}} \\
    \cmidrule(lr){3-8}\cmidrule(lr){9-12}
    \textbf{Target} & \textbf{Pairs} & \textbf{\keeper{}} & \textbf{Greedy} & \textbf{Prop.} & \textbf{Lookah.}
    & \textbf{QCEC$^-$} & \textbf{QCEC} & \textbf{\keeper{}} & \textbf{Greedy} & \textbf{Prop.} & \textbf{Lookah.} \\
    \midrule
    Qiskit O0 & 49 & 100.0\% & 100.0\% & 98.0\% & 93.9\% & 100.0\% & 100.0\% & 6.2 & 5.4 & 177 & 184 \\
Qiskit O1 & 49 & 100.0\% & 100.0\% & 98.0\% & 93.9\% & 100.0\% & 100.0\% & 5.8 & 5.4 & 212 & 183 \\
Qiskit O2 & 49 & 100.0\% & 100.0\% & 98.0\% & 93.9\% & 100.0\% & 98.0\% & 8.5 & 7.9 & 331 & 168 \\
Qiskit O3 & 49 & 100.0\% & 100.0\% & 98.0\% & 93.9\% & 100.0\% & 100.0\% & 8.5 & 7.9 & 331 & 168 \\
$\{R_Z,\sqrt{X},X,\mathrm{CZ}\}$ & 49 & 98.4\% & 93.9\% & 98.0\% & 91.8\% & 98.0\% & 98.0\% & 18 & 29 & 181 & 192 \\
$\{R_X,R_Z,\mathrm{CZ}\}$ & 49 & 98.8\% & 95.9\% & 95.9\% & 93.9\% & 95.9\% & 95.9\% & 23 & 55 & 184 & 202 \\
$\{R_{ZZ},R_X,R_Y,R_Z\}$ & 49 & 100.0\% & 100.0\% & 98.0\% & 98.0\% & 95.9\% & 95.9\% & 6.8 & 5.2 & 202 & 161 \\
\midrule
Heavy-hex, CX & 49 & 92.7\% & 91.8\% & 83.7\% & 87.8\% & 98.0\% & 93.9\% & 156 & 102 & 562 & 184 \\
Heavy-hex, ECR & 49 & 89.8\% & 89.8\% & 85.7\% & 85.7\% & 89.8\% & 85.7\% & 54 & 240 & 675 & 341 \\
Heavy-hex, CZ & 49 & 90.2\% & 87.8\% & 87.8\% & 85.7\% & 91.8\% & 89.8\% & 53 & 331 & 487 & 84 \\
Ring, ECR & 49 & 86.1\% & 85.7\% & 85.7\% & 85.7\% & 85.7\% & 81.6\% & 61 & 49 & 318 & 113 \\
Grid, $\{R_X,R_Z,\mathrm{CZ}\}$ & 49 & 90.6\% & 89.8\% & 81.6\% & 83.7\% & 89.8\% & 87.8\% & 45 & 85 & 243 & 272 \\
All-to-all, $R_{XX}$ & 49 & 95.9\% & 98.0\% & 95.9\% & 98.0\% & 93.9\% & 83.7\% & 32 & 13 & 286 & 24 \\
Line, CX & 49 & 92.7\% & 91.8\% & 83.7\% & 83.7\% & 98.0\% & 93.9\% & 229 & 146 & 1.3k & 871 \\
\midrule
TKET FullPeephole & 49 & 100.0\% & 100.0\% & 93.9\% & 91.8\% & 100.0\% & 100.0\% & 8.3 & 7.8 & 380 & 212 \\
TKET Synthesise & 49 & 100.0\% & 100.0\% & 93.9\% & 91.8\% & 100.0\% & 100.0\% & 5.9 & 5.5 & 379 & 210 \\
 
    \bottomrule
  \end{tabular}
  \caption{Frozen policies under distribution shift, per target: share
  of verified runs (\keeper{}) or pairs, for MQT QCEC without
  (QCEC$^-$) and with ZX checker, and mean peak DD nodes on the circuit pairs that all
  four DD schemes verify.}
  \label{tab:app-shift}
\end{table*}

\section{Hyperparameter Optimization}
\label{app:hpo}

We tuned hyperparameters with a 30-trial Optuna study; each trial
trained for $10^6$ steps under the standard curriculum and was scored
by mean episode return on a fixed pool of validation circuits.
Table~\ref{tab:app-hpo} lists the search space and selected configuration. The most consequential
selections are the discount factor and the
small entropy coefficient, both consistent with a
reward dominated by local cancellation decisions.

\begin{table}[!t]
  \centering
  \footnotesize
  \setlength{\tabcolsep}{4pt}
  \begin{tabular}{l l l}
    \toprule
    \textbf{Parameter} & \textbf{Search range} & \textbf{Selected} \\
    \midrule
    learning rate & log-unif.\ $[10^{-5},\,5{\times}10^{-4}]$ & $3.5{\times}10^{-4}$ \\
    discount factor $\gamma$ & unif.\ $[0.95,\,0.9999]$ & 0.954 \\
    entropy coef.\ & log-unif.\ $[10^{-4},\,0.05]$ & $1.34{\times}10^{-3}$ \\
    rollout ($n_{\mathrm{steps}}$) & $\{1024, 2048, 4096, 8192\}$ & 2048 \\
    batch size & $\{64, 128, 256, 512\}$ & 512 \\
    GAE $\lambda$ & unif.\ $[0.90,\,0.99]$ & 0.924 \\
    clip range & unif.\ $[0.10,\,0.40]$ & 0.126 \\
    epochs & $\{5, 10, 20\}$ & 10 \\
    network & \begin{tabular}[t]{@{}l@{}}$\{[128,128], [256,256],$\\ $\;[256,128], [512,256]\}$\end{tabular} & $[256, 128]$ \\
    \bottomrule
  \end{tabular}
  \caption{Optuna search space and selected configuration (30 trials,
  $10^6$ steps per trial, scored by mean episode return on a fixed
  validation pool). Ranges are log-uniform, uniform, or categorical
  sets.}
\label{tab:app-hpo}
\end{table}

\section{Training Distribution and Seeds}
\label{app:training}

The synthetic generator samples circuit families under the
general mixture given in Table~\ref{tab:app-mix}; each sampled
algorithmic circuit uses fresh random parameters, qubit count, and
depth (capped at $5n$), and is paired with its compiled circuit (optimization level~3)
over the gate set $\{R_Z, \sqrt{X}, X, \mathrm{CX}\}$. The transpiler is stochastic, and we draw seeds for training data from a range
disjoint from all evaluation artifacts; no MQT Bench file or
generator is ever invoked during training.

\begin{table}[!t]
  \centering
  \footnotesize
  \setlength{\tabcolsep}{4pt}
  \begin{tabular}{l r l}
    \toprule
    \textbf{Family} & \textbf{Wt.} & \textbf{Structure} \\
    \midrule
    Random (transpiled) & 30\% & Qiskit random circuits \\
    QAOA-like & 20\% & $R_Z/R_{ZZ}/R_X$ alt.\ layers \\
    QNN-like & 20\% & $R_Y$ layers + CX ladders \\
    GraphState-like & 15\% & $H$ + CZ/CX lattices \\
    BV-like & 10\% & CX fan-in to an ancilla \\
    QFT-like & 5\% & cascaded control phases \\
    \bottomrule
  \end{tabular}
  \caption{Training mixture.}
  \label{tab:app-mix}
\end{table}

\paragraph{Implementation and hardware.}
The framework is implemented in Python~3.12.2 with Qiskit~2.3.0,
MQT Core~3.4.1 (DD package), MQT QCEC~3.5.0, and NumPy~2.3.5. RL
training uses MaskablePPO from \texttt{sb3-contrib}~2.7.1 in the
\texttt{Stable-Baselines3} ecosystem \citep{stable-baselines3}. The
main policies are trained, and all times are measured, on a 2024
MacBook Air with an Apple M3 processor and 16\,GB unified memory; the
retrained variants of Appendix~\ref{app:ablation} are trained on a CPU
cluster. DD operations are primarily
CPU-bound and sensitive to memory latency. Training each model for
$10^7$ steps takes 1.84--2.15\,h (mean 1.99\,h): 1.93\,h for seeds 1525
and 2024, 2.10\,h for seed 7777, 1.84\,h for seed 314, and 2.15\,h for
seed 9999.

\section{Ablation Sensitivity Details}
\label{app:ablation}
 
\paragraph{Setup.}
All variants are retrained from scratch with the hyperparameters,
curriculum, and five seeds of the main policies on a CPU cluster, and
evaluated at $3{\times}10^6$, $5{\times}10^6$, and $10^7$ steps on the
156 equivalent MQT Bench pairs, and at $10^7$ steps on the random pairs.
The retrained control repeats the training of the main policies on the
cluster. Some runs reached the 24\,h job limit before $10^7$
steps; the tables give the number of seeds available at each
checkpoint. These evaluations use the structural identity test, so
their verified shares are lower bounds; on the random pairs, we
therefore omit the two pairs that only the tolerant test verifies.

\paragraph{Feature groups.}
An ablation zeroes a group of board columns in training and evaluation
(App.~\ref{app:mdp-details}): the peeks (columns 7--9), the matching
features (columns 10--13), both (columns 7--13), or only $\Delta^{\mathrm{peak}}$
(column 8). The \emph{strict} variants also zero out the global summaries
of the removed group: the best peeked $\Delta^{\mathrm{peak}}$ and
$\Delta^{\tau}$ for peeks, and the number of exact counterpart pairs
and the shared-signature fraction for matching.
Table~\ref{tab:app-abl} shows that removing peeks slows learning
(mean peak 11.4 and 45.8 strict at $3{\times}10^6$ steps) and leaves
larger worst cases on random circuits even after the variant catches up
on MQT Bench (maximum 627 and 136 vs.\ 45 nodes). Removing peeks and
matching fails at every budget; at $10^7$ steps, every seed of the
strict variant is worse than every control seed (mean peak 18.8--254.5
vs.\ 7.8--9.5, with 141--156 of 156 pairs verified). Removing matching
or $\Delta^{\mathrm{peak}}$ alone does not hurt; $\Delta^{\mathrm{peak}}$
follows from $\Delta^{\log}$ and the current and peak node counts in the
global context.

\begin{table*}[!t]
  \centering
  \footnotesize
  \begin{tabular}{l rrr rrr rrr rr}
    \toprule
    & \multicolumn{3}{c}{\textbf{$3{\times}10^6$ steps}} & \multicolumn{3}{c}{\textbf{$5{\times}10^6$ steps}}
    & \multicolumn{3}{c}{\textbf{$10^7$ steps}} & \multicolumn{2}{c}{\textbf{Random, $10^7$}} \\
    \cmidrule(lr){2-4}\cmidrule(lr){5-7}\cmidrule(lr){8-10}\cmidrule(lr){11-12}
    \textbf{Variant} & \textbf{Seeds} & \textbf{Ver.\,\%} & \textbf{Mean} & \textbf{Seeds} & \textbf{Ver.\,\%} & \textbf{Mean}
    & \textbf{Seeds} & \textbf{Ver.\,\%} & \textbf{Mean} & \textbf{Mean} & \textbf{Max} \\
    \midrule
    Control & 5 & 100.0 & 8.6 & 5 & 100.0 & 8.2 & 5 & 100.0 & 8.3 & 5.7 & 45 \\
No peeks & 4 & 99.7 & 11.4 & 2 & 98.7 & 9.4 & 2 & 100.0 & 8.9 & 8.4 & 627 \\
No peeks, strict & 5 & 96.5 & 45.8 & 5 & 99.6 & 15.3 & 2 & 100.0 & 8.7 & 7.2 & 136 \\
No matching & 5 & 100.0 & 8.5 & 5 & 100.0 & 8.1 & 5 & 100.0 & 7.9 & 5.7 & 43 \\
No matching, strict & 5 & 100.0 & 11.2 & 5 & 100.0 & 8.7 & 5 & 100.0 & 8.2 & 5.7 & 36 \\
No $\Delta^{\mathrm{peak}}$ & 5 & 100.0 & 8.6 & 5 & 100.0 & 8.5 & 5 & 100.0 & 8.4 & 5.8 & 84 \\
No $\Delta^{\mathrm{peak}}$, strict & 5 & 100.0 & 8.5 & 5 & 100.0 & 7.9 & 4 & 100.0 & 7.8 & 5.7 & 31 \\
No peeks/matching & 5 & 91.9 & 147.5 & 5 & 96.0 & 217.8 & 5 & 93.7 & 95.3 & 11.0 & 138 \\
No peeks/matching, strict & 5 & 90.4 & 194.4 & 5 & 90.3 & 228.5 & 5 & 97.2 & 119.4 & 12.3 & 220 \\

    \bottomrule
  \end{tabular}
  \caption{Retrained feature ablations: seeds evaluated, share of
  verified runs, and mean peak DD nodes (mean over seeds) on the 156
  equivalent MQT Bench pairs, and mean and maximum peak on 967 random
  pairs.}
  \label{tab:app-abl}
\end{table*}

\paragraph{Reward weights.}
The reward weights were set by hand during development to rank the
terms (new peak~4, shrink~1, trace~0.75, growth~0.25, step cost~0.01,
terminal peak~3, trace-gate exponent~2) and were not tuned on
evaluation data. Table~\ref{tab:app-sens} scales each by $0.8$ or $1.2$.
At $3{\times}10^6$ steps, four variants still average 16.6--110.7 nodes
because of one or two slow seeds; at $10^7$ steps, all variants except
\emph{new peak~$\times1.2$} reach 7.8--10.3 nodes with at least 99.2\% of the
runs verified. In that variant, seed 1525 does not converge (mean peak
182, 149 of 156 pairs), while the other four seeds reach 7.9--8.4. On
the random pairs, two variants have a maximum peak of 687 nodes,
against 45 for the control.

\paragraph{Frontier window and peeks.}
$W=20$ equals the largest training width, and a frontier holds at most
one gate per qubit, so \keeper{} never needs to truncate for circuits with up to 20 qubits
(Table~\ref{tab:app-trunc}); at 21--30 qubits, 6.7\% of the steps are
truncated. Retraining with $W=10$, which truncates 16.8\% of the steps
on MQT Bench, still verifies every pair; $W=40$, $K=2$, and $K=8$ also
perform like the control (Table~\ref{tab:app-sens}). Without peeks
($K=0$), learning fails at every budget, as for the feature ablation.

\begin{table*}[!t]
  \centering
  \footnotesize
  \begin{tabular}{l rrr rrr rrr rr}
    \toprule
    & \multicolumn{3}{c}{\textbf{$3{\times}10^6$ steps}} & \multicolumn{3}{c}{\textbf{$5{\times}10^6$ steps}}
    & \multicolumn{3}{c}{\textbf{$10^7$ steps}} & \multicolumn{2}{c}{\textbf{Random, $10^7$}} \\
    \cmidrule(lr){2-4}\cmidrule(lr){5-7}\cmidrule(lr){8-10}\cmidrule(lr){11-12}
    \textbf{Variant} & \textbf{Seeds} & \textbf{Ver.\,\%} & \textbf{Mean} & \textbf{Seeds} & \textbf{Ver.\,\%} & \textbf{Mean}
    & \textbf{Seeds} & \textbf{Ver.\,\%} & \textbf{Mean} & \textbf{Mean} & \textbf{Max} \\
    \midrule
    Control & 5 & 100.0 & 8.6 & 5 & 100.0 & 8.2 & 5 & 100.0 & 8.3 & 5.7 & 45 \\
New peak (4) $\times0.8$ & 5 & 100.0 & 11.1 & 5 & 100.0 & 8.7 & 5 & 100.0 & 10.3 & 6.2 & 687 \\
New peak (4) $\times1.2$ & 5 & 100.0 & 9.9 & 5 & 98.2 & 39.3 & 5 & 99.1 & 42.9 & 5.7 & 48 \\
Growth (0.25) $\times0.8$ & 5 & 98.2 & 28.1 & 5 & 100.0 & 32.2 & 4 & 99.2 & 9.4 & 6.0 & 71 \\
Growth (0.25) $\times1.2$ & 5 & 100.0 & 8.2 & 5 & 100.0 & 8.0 & 5 & 100.0 & 8.1 & 6.0 & 687 \\
Shrink (1) $\times0.8$ & 5 & 100.0 & 8.2 & 4 & 100.0 & 8.0 & 4 & 100.0 & 8.3 & 5.6 & 28 \\
Shrink (1) $\times1.2$ & 5 & 100.0 & 8.1 & 5 & 100.0 & 8.3 & 5 & 100.0 & 8.9 & 5.7 & 31 \\
Trace (0.75) $\times0.8$ & 5 & 100.0 & 8.2 & 5 & 100.0 & 8.0 & 5 & 100.0 & 8.0 & 5.6 & 31 \\
Trace (0.75) $\times1.2$ & 5 & 100.0 & 8.7 & 5 & 100.0 & 8.0 & 5 & 100.0 & 8.2 & 5.7 & 66 \\
Step cost (0.01) $\times0.8$ & 5 & 100.0 & 8.2 & 5 & 100.0 & 8.0 & 5 & 100.0 & 8.1 & 5.6 & 23 \\
Step cost (0.01) $\times1.2$ & 5 & 99.7 & 40.3 & 5 & 99.9 & 20.5 & 4 & 100.0 & 9.2 & 5.6 & 50 \\
Terminal peak (3) $\times0.8$ & 5 & 98.7 & 16.6 & 5 & 100.0 & 9.5 & 5 & 100.0 & 8.4 & 5.5 & 28 \\
Terminal peak (3) $\times1.2$ & 5 & 100.0 & 110.7 & 4 & 100.0 & 7.9 & 2 & 100.0 & 7.8 & 5.5 & 26 \\
Trace gate exp.\ (2) $\times0.8$ & 5 & 100.0 & 8.3 & 5 & 100.0 & 8.0 & 5 & 100.0 & 8.0 & 5.6 & 19 \\
Trace gate exp.\ (2) $\times1.2$ & 5 & 100.0 & 8.3 & 5 & 100.0 & 7.9 & 5 & 100.0 & 7.8 & 5.5 & 31 \\
$W=10$ & 5 & 100.0 & 8.6 & 5 & 100.0 & 8.3 & 5 & 100.0 & 8.5 & 5.5 & 31 \\
$W=40$ & 5 & 100.0 & 8.1 & 5 & 100.0 & 8.8 & 5 & 100.0 & 7.9 & 5.5 & 22 \\
$K=0$ & 5 & 87.4 & 250.6 & 4 & 94.6 & 205.5 & 4 & 95.0 & 117.9 & 13.5 & 229 \\
$K=2$ & 5 & 100.0 & 9.0 & 5 & 100.0 & 8.7 & 5 & 100.0 & 8.5 & 5.7 & 55 \\
$K=8$ & 5 & 99.1 & 22.5 & 5 & 100.0 & 8.2 & 4 & 100.0 & 8.2 & 5.6 & 34 \\
 
    \bottomrule
  \end{tabular}
  \caption{Retrained reward and window variants (default values in
  parentheses), with the same columns as Table~\ref{tab:app-abl}.}
  \label{tab:app-sens}
\end{table*}

\begin{table}[!t]
  \centering
  \footnotesize
  \setlength{\tabcolsep}{2.5pt}
  \begin{tabular}{l l rrrrr}
    \toprule
    \textbf{Suite} & \textbf{Qubits} & \textbf{Runs} & \textbf{$>W$\,\%} & \textbf{Trunc.} & \textbf{$>K$\,\%} & \textbf{Max} \\
    \midrule
    MQT Bench & 2--20 & 925 & 0.0 & 0 & 34.8 & 20 \\
Random & 4--20 & 3130 & 0.0 & 0 & 41.0 & 18 \\
Random & 21--30 & 1715 & 0.6 & 105 & 68.9 & 25 \\
MQT Bench & 21--30 & 450 & 6.7 & 400 & 50.0 & 30 \\
Recompiled & 4--20 & 1715 & 0.0 & 0 & 34.0 & 20 \\
 
    \bottomrule
  \end{tabular}
  \caption{Frontier sizes of the main policies: share of steps in which a
  frontier exceeds $W=20$ or $K=4$ gates, runs with any truncation, and
  the largest frontier.}
  \label{tab:app-trunc}
\end{table}

\end{document}